%% file: main.tex
\documentclass[11pt]{article}

\usepackage{acl}
\usepackage[T1]{fontenc}
\usepackage[utf8]{inputenc}
\usepackage{times}
\usepackage{latexsym}
\usepackage{inconsolata}
\usepackage{microtype}
\usepackage{graphicx}
\usepackage{booktabs}
\usepackage{multirow}
\usepackage{amsmath}
\usepackage{amssymb}
\usepackage{xcolor}
\usepackage{xspace}
\hypersetup{pdftitle={ProofKV: Compiling Complete Evidence Chains into Reusable KV Memory for Structured-Evidence QA}, pdfauthor={Xingjian Zhang}}

\newcommand{\proofkv}{\textsc{ProofKV}\xspace}

\newcommand{\bytes}{\operatorname{Bytes}}
\newcommand{\ind}{\mathbb{I}}
\newcommand{\repourl}{https://github.com/XingjianZhang-dev/ProofKV}
\newcommand{\hfurl}{https://huggingface.co/XingjianZhangDev}

\title{ProofKV: Compiling Complete Evidence Chains into Reusable KV Memory\\for Structured-Evidence QA}

\author{Xingjian Zhang \\
  Carnegie Mellon University, Pittsburgh, PA, USA \\
  \texttt{xingjiaz@andrew.cmu.edu}}

\begin{document}
\maketitle

\begin{abstract}
KV-cache eviction and prompt compression decide what a long-context model keeps
by scoring tokens, chunks, or heads one at a time. Multi-hop questions break
that assumption: the answer needs every link of an evidence chain. On MuSiQue,
SnapKV keeps 90.5\% of gold-evidence tokens across its caches yet answers at
14.3 F1: no cache holds a complete chain. \proofkv reads a document once into a
reusable evidence index, composes evidence chains for each question with a
small scorer, and prefills the decoder only over the chains that fit a KV-byte
budget. On a held-out MuSiQue test ($n{=}500$), 46.0\% of questions keep a
complete gold chain at 512 tokens, against 27.0\% when the same scorer ranks
spans independently. On five structured-evidence QA tasks with two decoders and
exact 128/256/512-token caps, \proofkv is the best compact method in every
cell: $+13.32$ F1 over same-scorer independent ranking and $+19.33$ over
LLMLingua-2 at identical token counts; the gains hold on a 14B decoder.
Removing one link at equal bytes costs 10.6--15.6 F1 across MuSiQue, HotpotQA,
and 2WikiMultiHopQA. Reusing the index across queries makes end-to-end serving
1.16--1.84$\times$ faster than full context.
\end{abstract}

\section{Introduction}

A long-context language model stores a key and a value vector for every layer
and every prompt token, so its KV cache grows linearly with the prompt and often
dominates inference memory. One line of work evicts cached states after prefill
by recency, attention mass, persistence, or learned importance
\citep{xiao2024streamingllm,zhang2023h2o,liu2023scissorhands,li2024snapkv,cai2025pyramidkv};
another compresses the visible prompt before prefill
\citep{jiang2023llmlingua,pan2024llmlingua2}. Newer systems keep semantic
chunks, propagate importance over similarity graphs, or coordinate coverage
across heads and layers
\citep{liu2025chunkkv,li-etal-2025-graphkv,roy2026kvec}. These methods differ in
what they score, but they share one assumption: a retained set is worth the sum
of what its units are worth on their own.

Multi-hop questions do not work that way. Take \emph{``Who directed the film
starring the actor who played X?''} Span~A names the actor who played X; span~B
says that this actor starred in film~F; span~C says that D directed~F. No single
span looks important: B and C never mention X, and none of the three needs to
attract much attention or share many words with the question. Yet if B is
dropped, A and C are no longer linked and D cannot be derived. Keeping two of
three links is not two-thirds useful. We call such an ordered chain of spans,
from one that anchors the question to one that holds the answer, a \emph{proof}.
A proof helps only if all of its spans survive, and when several proofs support
the answer, any one of them is enough.

A deployed compressor shows how much this matters. On 128 MuSiQue questions,
SnapKV with 512 tokens per head retains, across its layer--head caches, tokens
from every gold span of every question and 90.5\% of all gold tokens, and still
answers at 14.3 F1. A 512-token chain chosen before prefill answers at 34.0
(Figure~\ref{fig:evidence}a). Touching each span is not the same as keeping a
chain the decoder can follow.

\begin{figure*}[t]
  \centering
  \includegraphics[width=\textwidth]{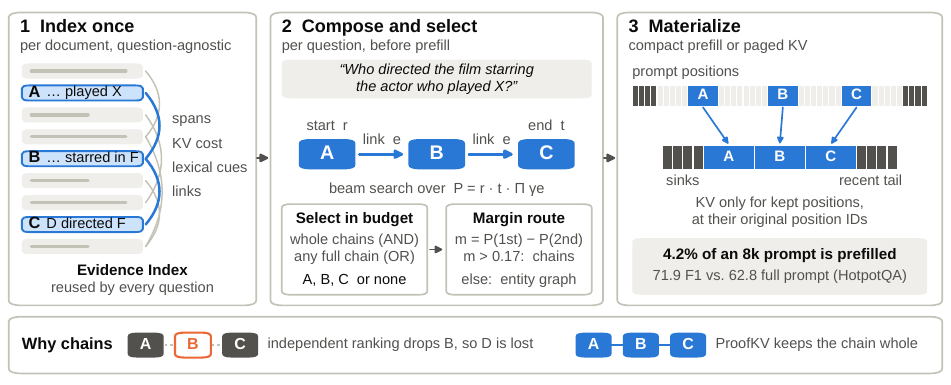}
  \caption{\textbf{\proofkv in one pass.} The document is indexed once. Each
  question then composes evidence chains over that index, keeps the chains that
  fit the KV-byte budget, and prefills the decoder only over the kept
  positions, with original position IDs restored. In the running example, the
  chain A$\rightarrow$B$\rightarrow$C is kept or dropped as a whole.}
  \label{fig:overview}
\end{figure*}

\proofkv\footnote{\raggedright Code, data, and scorer checkpoints:
\url{\repourl} and \url{\hfurl}.} builds memory around complete chains
(Figure~\ref{fig:overview}). It works before prefill and separates document work
from query work. A reusable \emph{Evidence Index} is built once per document: it
segments the text, records each span's true KV cost, and proposes candidate
links between spans. For each question, a compact scorer picks likely first and
last spans and scores directed links; beam search composes them into candidate
proofs; and a selector keeps the proofs that fit a KV-byte budget. The decoder
then prefills only the selected positions, with their original position IDs.
Because the index is query-agnostic, its cost is paid once and shared by every
later question about the same document.

We evaluate each step where it can fail. A held-out test measures whether
complete chains are retained. Exact-cap comparisons pit \proofkv against
post-prefill eviction, a prompt compressor, an independent selector that shares
its scorer, and a multi-hop iterative retriever built from its own encoder.
Equal-byte interventions then remove one link at a time, and serving
measurements include the selector's own cost. Our contributions are:

\begin{itemize}
  \item We cast KV selection for structured-evidence QA as budgeted retention of
  complete evidence chains, and build a query-conditioned text-to-KV compiler
  around a reusable document index.
  \item On a held-out MuSiQue test, composing chains lifts the share of
  questions with a complete gold chain from 27.0\% (same scorer, independent
  ranking) to 46.0\% at 512 tokens. On five tasks and two decoders, \proofkv
  gains 13.32 F1 over that same-scorer control and 19.33 over LLMLingua-2 at
  identical token counts.
  \item Removing one link from the selected chain at equal bytes costs
  10.6--15.6 F1 on three datasets and two span granularities, and index reuse
  yields selector-inclusive speedups of 1.16--1.84$\times$ on an H100.
\end{itemize}

\section{Related Work}

\paragraph{KV eviction and compression.}
StreamingLLM keeps attention sinks and a recent window
\citep{xiao2024streamingllm}; H$_2$O and Scissorhands keep heavy hitters or
persistent states \citep{zhang2023h2o,liu2023scissorhands}. FastGen, SnapKV,
PyramidKV, and Ada-KV allocate capacity from attention structure
\citep{ge2024fastgen,li2024snapkv,cai2025pyramidkv,feng2025adakv}. ChunkKV
changes the unit to semantic chunks \citep{liu2025chunkkv}; GraphKV propagates
importance over key-similarity edges \citep{li-etal-2025-graphkv}; K-VEC
coordinates coverage across heads and layers \citep{roy2026kvec}; HeadKV
reallocates budgets across heads \citep{fu2025headkv}. ClusterAttn, SCOPE,
IntentKV, REAL, ContrastKV, and CompressKV refine which cached states survive
\citep{zhang-etal-2025-clusterattn,wu-etal-2025-scope,zhao-etal-2026-question,
li-etal-2026-real,chen-etal-2026-contrastkv,lin2026compresskv}. All of them
decide after prefill and score units separately. \proofkv decides before
prefill and values a retained set by whether it contains a complete chain.

\paragraph{Prompt compression and reusable memory.}
LLMLingua and LLMLingua-2 shorten the visible prompt
\citep{jiang2023llmlingua,pan2024llmlingua2}. LongLLMLingua adds question-aware
coarse-to-fine compression and reorders documents by relevance
\citep{jiang-etal-2024-longllmlingua}; reordering moves text to new positions,
whereas \proofkv keeps every retained token at its original position so that
the compact cache can be paged and reused. Quest and RetrievalAttention
retrieve query-relevant KV blocks
\citep{tang2024quest,liu2024retrievalattention}, PagedAttention makes
non-contiguous KV pages practical \citep{kwon2023pagedattention}, and KVzip and
CacheNotes build query-agnostic reusable caches
\citep{kim2025kvzip,corallo-etal-2026-cachenotes}. \proofkv keeps its reusable
structure in visible text, so the selected evidence and its physical cost can
be inspected.

\paragraph{Multi-hop evidence retrieval.}
Open-domain QA has long recognized that multi-hop evidence must be found
jointly. Path retrievers walk a graph of passages \citep{asai2020learning};
GoldEn and multi-hop dense retrieval reformulate the query hop by hop
\citep{qi-etal-2019-answering,xiong2021answering}; IRCoT interleaves retrieval
with reasoning steps \citep{trivedi-etal-2023-interleaving}; Beam Retrieval
scores whole passage sequences \citep{zhang-etal-2024-end}; QFE extracts
supporting sentences sequentially and HGN reasons over a hierarchical graph
\citep{nishida-etal-2019-answering,fang-etal-2020-hierarchical}. These systems
choose passages for a reader. \proofkv applies the same insight to a different
decision: which positions of a prompt that is already in hand become KV, under
a byte budget, with a document index that later queries reuse.
Section~\ref{sec:heldout} compares against an iterative retriever built from
our own encoder.

\paragraph{Benchmarks.}
HotpotQA, 2WikiMultiHopQA, and MuSiQue supply annotated supporting facts for
two- to four-hop questions
\citep{yang-etal-2018-hotpotqa,ho-etal-2020-constructing,trivedi-etal-2022-musique};
Qasper and LongBench add document-level QA
\citep{dasigi-etal-2021-dataset,bai2024longbench,bai-etal-2025-longbench}, and
RULER stresses synthetic long-range tracking \citep{hsieh2024ruler}. Gold
supports are used only for training labels and evaluation; at inference
\proofkv sees the document and the question.

\section{Problem Setting}
\label{sec:problem}

The system receives a document $D$, a question $q$, and a physical budget $B$
in KV bytes. Before prefill it outputs token positions $S(q,D)$ whose
materialized cache satisfies $\bytes(S)\le B$. It may read the text of $D$ and
$q$; it may not read gold supports, the answer, or any decoder signal such as
logits, hidden states, or attention. The decoder then runs prefill over the
selected positions only, with their original position IDs. Post-prefill
eviction is a different setting, because the decoder first sees the whole
prompt and cached states are removed afterwards. We therefore compare within a
setting where possible: prompt compressors and same-scorer controls see exactly
what \proofkv sees, while eviction baselines are matched on the final KV cap.

\paragraph{Spans, proofs, and completeness.}
A document is a sequence of \emph{spans} (sentences or paragraphs). A
\emph{proof} $p=(s_0,\dots,s_m)$ is an ordered chain of spans linked by
directed relations, from a span that anchors the question to one that holds the
answer. A selection $S$ is \emph{proof-complete} when it contains every span of
at least one valid proof. Ranking spans independently is the special case in
which every proof has a single span. \emph{Proof-complete recall} (PCR) is the
share of questions whose selection contains every span of a gold chain:
\begin{equation}
\begin{aligned}
\pcr@B={}&\frac{1}{|\mathcal D|}\sum_{x\in\mathcal D}\\[-2pt]
&\ind\bigl[\exists\, p\in\mathcal P_{\mathrm{gold}}(x): p\subseteq S_B(x)\bigr].
\end{aligned}
\end{equation}
Gold proofs enter only this metric and the training labels.

\paragraph{Reuse.}
Document analysis is shared across questions. An index $\mathcal I(D)$ is built
once, and only a small overlay $\mathcal O(q,\mathcal I)$ is computed per
question, so $Q$ questions about one document cost
\begin{equation}
T_{\mathrm{index}}(D)+\sum_{j=1}^{Q}T_{\mathrm{overlay}}(q_j,\mathcal I(D))
\end{equation}
instead of $Q$ full document analyses.

\section{\proofkv}
\label{sec:method}

\proofkv makes four moves. \textbf{(1)~Index once.} Split the document into
spans; store each span's token interval, KV cost, and cheap lexical cues; and
propose candidate links between spans that share an entity, a date, a defined
term, or a rare word. Nothing here depends on a question. \textbf{(2)~Compose
per question.} A small cross-encoder scores which spans could start a chain,
which could end one, and which candidate links hold for this question; beam
search assembles the highest-scoring chains. \textbf{(3)~Select and route.}
Keep the set of complete chains with the highest score that fits the byte
budget; if the two best chains are too close to call, hand the question to an
entity-graph selector. \textbf{(4)~Materialize.} Prefill the decoder over the
kept positions only. In the running example, step~1 links A--B through the
actor and B--C through the film; step~2 scores A as a start, C as an end, and
A$\rightarrow$B$\rightarrow$C as a chain; step~3 keeps all three spans or none;
step~4 builds KV for those spans plus a few anchor tokens. The rest of this
section specifies each step.

\subsection{Reusable Evidence Index}

For a document with $N$ spans the index is
\begin{equation}
\mathcal I(D)=\{(s_i,c_i,\phi_i,\mathcal E_i)\}_{i=1}^{N},
\end{equation}
where $s_i$ is the token interval and text of span $i$, $c_i$ its all-layer KV
cost in bytes, $\phi_i$ a 64-dimensional hashed bag-of-words embedding, and
$\mathcal E_i$ its cues: capitalized entity strings, years, variable names,
defined terms, content words, and flags for negation, state change, and causal
markers, all extracted with regular expressions. Spans are the annotated
sentences for HotpotQA and 2WikiMultiHopQA and the paragraphs for MuSiQue; the
five-task suite uses a punctuation-based splitter with no task-specific parser.
A directed candidate link is proposed between two spans when their cues
overlap, and it carries one of eight coarse relation labels (for example
coreference, temporal, causal support, or lexical bridge) assigned by a fixed
precedence over the shared cues (Appendix~\ref{app:frontend}). The graph is deliberately high-recall: it says
which spans \emph{could} be connected, and leaves the question-specific
decision to the scorer.

\subsection{Query Overlay: Scoring and Search}

The scorer is a MiniLM-L12-H384 cross-encoder \citep{wang2020minilm} with three
heads: $r(s\mid q)$, the probability that span $s$ starts a proof;
$t(s\mid q)$, the probability that it ends one; and a nine-way classifier
(the eight relation labels plus \textsc{none}) for a directed pair $(s_i,s_j)$. Let
$e(s_i,s_j\mid q)$ be the probability of the predicted non-\textsc{none}
label. The heads are trained on gold chains with the loss
\begin{equation}
\begin{aligned}
\mathcal L={}&
\mathcal L_{\mathrm{start}}+\mathcal L_{\mathrm{end}}
+\mathcal L_{\mathrm{link}}\\
&+\lambda_p\mathcal L_{\mathrm{proof}}
+\lambda_b\mathcal L_{\mathrm{bytes}}
+\lambda_c\mathcal L_{\mathrm{cal}} ,
\end{aligned}
\label{eq:loss}
\end{equation}
where $\mathcal L_{\mathrm{start}}$ and $\mathcal L_{\mathrm{end}}$ are the
binary cross-entropies of the start and end heads, $\mathcal L_{\mathrm{link}}$
is the nine-way cross-entropy of the link head,
$\mathcal L_{\mathrm{proof}}$ is the mean negative log-probability that each
head assigns to its positives (so that every gold link of a chain keeps
probability mass), $\mathcal L_{\mathrm{bytes}}$ is the mean of
$r(s\mid q)\,c_s/128$ over negative start spans with $c_s$ in tokens (so that
long distractors are penalized more), and $\mathcal L_{\mathrm{cal}}$ is the
squared error between each head's positive probability and its label. We use
$\lambda_p{=}0.5$, $\lambda_b{=}0.05$, and $\lambda_c{=}0.2$. Gold supports are
untyped, so each gold directed pair takes the label that the query-agnostic
index proposes for it. Hard negatives include reversed gold links, shortcuts
across two proofs, correct endpoints joined through a wrong middle, and correct
end spans reached from a wrong source; they force the scorer to model direction
and composition, not topic. Label derivation, optimizer settings, and the
curriculum are given in Appendices~\ref{app:frontend} and~\ref{app:training}.

At inference the 32 highest-scoring spans and a dense core of four spans bound
the pairs that are scored; a link is kept when its predicted label is not
\textsc{none} and $e\ge 0.35$. Beam search opens the 16 best start spans with
width 8 and at most 8 links, and returns at most 8 proofs. A proof
$p=(s_0,\dots,s_m)$ receives the score
\begin{equation}
P(p)=r(s_0\mid q)\,t(s_m\mid q)\prod_{j=1}^{m}\gamma\,e(s_{j-1},s_j\mid q),
\label{eq:pathscore}
\end{equation}
with a per-link length prior $\gamma=\exp(-0.04)$; a link labeled
\emph{contradiction} is additionally scaled by 0.55 when the question contains
no negation. $P(p)\in[0,1]$ is a bounded score, not a normalized distribution
over proofs.

\subsection{Selection under a Byte Budget}

Every span inside a proof is required (AND); any one retained proof can support
the answer (OR). For a selected span set $S$,
\begin{equation}
F(S)=1-\prod_{p\in\mathcal P(q,D)}\bigl(1-P(p)\,\ind[p\subseteq S]\bigr).
\label{eq:andor}
\end{equation}
\proofkv maximizes $F$ subject to $\bytes(S)\le B$. Because at most eight
proofs enter selection, a subset beam of 128 states evaluates unions of proofs
with their true, deduplicated byte cost. A simpler variant takes proofs in score
order and unions them until the budget is reached; the two coincide on our
held-out test (Section~\ref{sec:heldout}).

The objective differs from additive ranking in a specific way. If
$p=\{a,b,c\}$ is the only proof, then
\begin{equation}
F(S\cup\{a\})-F(S)=
\begin{cases}
P(p), & \{b,c\}\subseteq S,\\
0, & \text{otherwise.}
\end{cases}
\label{eq:complement}
\end{equation}
The last missing link is worth the whole chain and every earlier link is worth
nothing by itself. A score assigned to each span independently cannot represent
this, which is why the top spans of several chains can be a worse choice than
one complete lower-ranked chain.

\subsection{Held-Out Margin Routing}
\label{sec:routing}

Chains are the right unit when the overlay separates one chain from its
alternatives; when it does not, an entity graph is the safer selector. Let
$p_1,p_2$ be the two best proofs and $m=P(p_1)-P(p_2)$ (or $P(p_1)$ if there is
only one). The router uses the chain selector when
$m>0.17$ and an adaptive entity-graph selector otherwise. Both obey the same
budget and feed the same compiler. The threshold was chosen by block
cross-validation on development intervals and frozen before the evaluation in
Section~\ref{sec:routing-results}; the router sees neither the task identity
nor any decoder output.

The margin $m$ is a gap between unnormalized scores, not an estimated
probability of failure, and the router comes with no risk--coverage guarantee.
We tested the stricter alternative directly: a confidence-only gate that
abandons compression for full context when scores are low. With a target of at
most 2\% selective error at 80\% coverage, no threshold qualifies, and an
adaptive variant accepts 34 of 1,017 test questions
(Appendix~\ref{app:reuse-risk}). \proofkv therefore routes between two compact
selectors instead of abstaining, and Section~\ref{sec:routing-results}
evaluates that choice on held-out questions.

\subsection{Compiling the Selection into KV}
\label{sec:compile}

The compiler unions the selected spans with four sink tokens and a recent tail,
sorts and deduplicates the positions, and restores their original position IDs.
Compact prefill processes only these positions and materializes only their KV;
for paged serving the same positions are requested as 16-token KV pages. All
layers share one selection, stored in BF16, with an optional INT8 tier for
auxiliary tokens. The compiler can also pad each span with a boundary halo of
$h$ tokens per side: on a compiler-fidelity probe, $h{=}8$ raises multi-hop
exactness from 93.8\% to 100\% (Appendix~\ref{app:compiler}). All accuracy
results in this paper use $h{=}0$, so every reported budget consists of
selected evidence, sink tokens, and the recent tail only.

\section{Experimental Setup}
\label{sec:setup}

\paragraph{Scorer checkpoints.}
The scorer is trained in replay stages on the training splits of HotpotQA,
2WikiMultiHopQA, and MuSiQue plus generated chains
(Appendix~\ref{app:training}). Three checkpoints of this one curriculum appear
in the paper, and Table~\ref{tab:checkpoints} names the one behind every
result. The \emph{held-out MuSiQue test} is a set of 500 test questions that
\proofkv was scored on once, with the MuSiQue-replay checkpoint, after its
selection policy had been frozen. The final checkpoint interpolates two stages
with weight 0.90, chosen on HotpotQA validation and MuSiQue development; it
produces the five-task, 14B, packed-context, intervention, routing, and serving
results. All held-out and downstream results use one selection policy: 32
candidates, a four-span dense core, beam 8, and at most eight links and eight
proofs.

\begin{table}[t]
  \centering
  \small
  \input{tables/checkpoints.tex}
  \caption{\textbf{Checkpoint behind every result.} All three come from one
  curriculum; the final checkpoint is the interpolation
  $0.1\,\theta_{\text{mixed}}+0.9\,\theta_{\text{last}}$.}
  \label{tab:checkpoints}
\end{table}

\paragraph{Held-out selector test.}
We report PCR at 256 and 512 retained tokens on the 500 MuSiQue questions.
References are BM25 \citep{robertson2009probabilistic}, a hybrid reranker that
fuses BM25 and embedding ranks, similarity-graph propagation, the same scorer
ranking spans independently, a single chain, and an oracle that keeps the gold
chain whenever it fits.

\paragraph{Five-task suite.}
Our main downstream comparison uses a frozen interval of 46 examples from each
of Qasper, MultiFieldQA, HotpotQA, 2WikiMultiHopQA, and MuSiQue in LongBench
format, chosen so that the full prompt fits the decoder window and Full is a
valid reference. Qwen2.5-7B-Instruct \citep{yang2025qwen25} and
Mistral-7B-Instruct-v0.2 \citep{jiang2023mistral} see identical examples at
128/256/512-token caps, which gives 1,380 paired observations. \emph{Root}
shares \proofkv's scorer but ranks start spans independently; LLMLingua-2 sees
the same text, uses compact prefill, and keeps \emph{exactly} as many tokens.
Qasper and MultiFieldQA never appear in scorer training and form the external
endpoint. StreamingLLM, SnapKV, PyramidKV, and ChunkKV are matched on the final
KV cap. A Qwen2.5-14B run, frozen before any prediction was seen, tests decoder
scale.

\paragraph{Packed long contexts.}
Natural HotpotQA questions are packed with other documents to 8k, 16k, and 32k
prompt tokens (128 questions per length), with an 8\% nominal budget. We also
report exact 128/256/512-token budgets and three packing seeds, and two
replacement distractor pools: pages with the highest TF-IDF similarity to the
question, and pages that mention the question's entities.

\paragraph{Equal-byte interventions.}
On 128 MuSiQue test questions, disjoint from those used for generation
matrices, every arm retains exactly 512 tokens: the selected chains, the same
chains after the targets of candidate links are shuffled, after links are
randomized, or with the middle span of each chain removed and the freed bytes
refilled with gold-agnostic filler. We repeat the
experiment on 244 further MuSiQue questions, on HotpotQA at paragraph and
sentence granularity, and on 2WikiMultiHopQA.

\paragraph{Routing and serving.}
The 0.17 threshold is evaluated on 128 held-out questions per task from MuSiQue
and 2WikiMultiHopQA at 8k, 16k, and 32k, and on a second interval of 64
questions per task with 4/8/12\% budgets. Serving uses vLLM with Qwen2.5-7B on
one NVIDIA H100 NVL (94\,GB), with 80 paired batches per regime.

\paragraph{Statistics and scope.}
Answer quality is token-level F1. Paired differences use bootstrap intervals
and sign-flip tests on per-question values (10,000 resamples; 50,000 for the
five-task and routing endpoints, with Holm correction across endpoints). The
claims of this paper concern structured-evidence QA. On LongBench~v2
\citep{bai-etal-2025-longbench}, which mixes summarization, classification,
code, and QA and whose inputs exceed the 32k window in 97 of 128 sampled cases,
\proofkv keeps 1.15\% of the KV and retains 85\% of Full's accuracy (31.25
vs.\ 36.72; Appendix~\ref{app:negative-branches}).

\section{Results}

\subsection{Composing Chains on the Held-Out Test}
\label{sec:heldout}

\begin{figure*}[t]
  \centering
  \includegraphics[width=\textwidth]{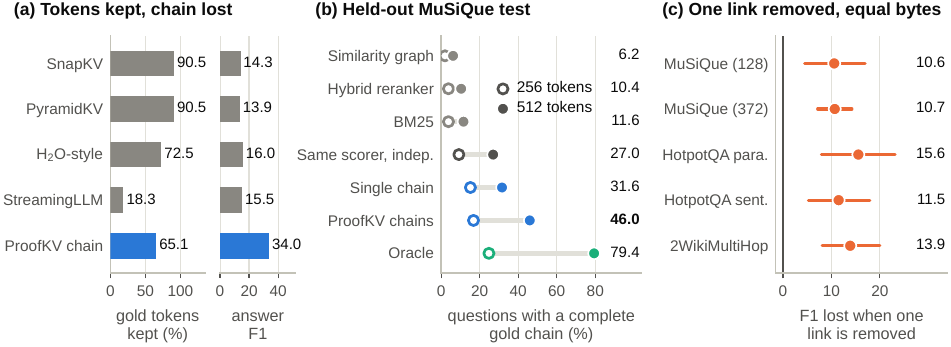}
  \caption{\textbf{Evidence for the chain as the unit of memory.}
  (a)~MuSiQue, 512 tokens ($n{=}128$): eviction methods retain gold tokens
  somewhere in their layer--head caches (union shown) yet answer far below a
  chain selected before prefill. (b)~Held-out MuSiQue test ($n{=}500$): share of
  questions whose selection contains a complete gold chain. (c)~F1 lost when one
  link is removed from the selected chain at equal bytes, with 95\% intervals.}
  \label{fig:evidence}
\end{figure*}

Figure~\ref{fig:evidence}(b) reads as a staircase. At 512 tokens the hybrid
reranker keeps a complete gold chain for 10.4\% of questions and BM25 for
11.6\%. Ranking spans independently with our learned scorer reaches 27.0\%, so
the scorer alone is worth 16.6 points. Composing chains with the same scorer
reaches 46.0\%, a further $+19.0$ (95\% CI $[14.8,23.2]$) and $+35.6$ over the
reranker ($[31.0,40.0]$). At 256 tokens the three steps are 3.8, 9.2, and 16.8.
A single chain reaches 31.6\% at 512, so keeping alternative chains adds 14.4
points. Score-ordered union and the AND/OR objective of
Equation~\ref{eq:andor} are indistinguishable here (46.0 vs.\ 46.2): the gain
comes from composing complete chains, and both selection rules deliver it.

\begin{table}[t]
  \centering
  \small
  \resizebox{\columnwidth}{!}{\input{tables/oracle_gap.tex}}
  \caption{\textbf{Where complete chains are lost.} Each question is assigned
  to the first stage at which its gold chain drops out.}
  \label{tab:oracle-gap}
\end{table}

\paragraph{Where the remaining headroom is.}
The oracle reaches 79.4\%; the other 20.6\% of gold chains do not fit in 512
tokens. Table~\ref{tab:oracle-gap} traces each remaining question to the first
stage at which its gold chain is lost. Every gold span is a candidate by
construction, so span coverage costs nothing. Of the 33.4 points between
\proofkv and the oracle, 26.2 are scoring: a gold link that the scorer
under-scored (16.2) or a start or end span that it scored below the search gate
(10.0). Another 3.4 are complete chains that were found but outranked. Missing
candidate links and beam pruning together account for 3.6 points, one question
in 500 has a link predicted only in the reverse direction, and none is lost to
a wrong relation label. The headroom is thus in the scorer, a component that
can be retrained without touching the index, the search, or the compiler;
Appendix~\ref{app:examples} walks through examples of each case.

\begin{figure*}[t]
  \centering
  \includegraphics[width=\textwidth]{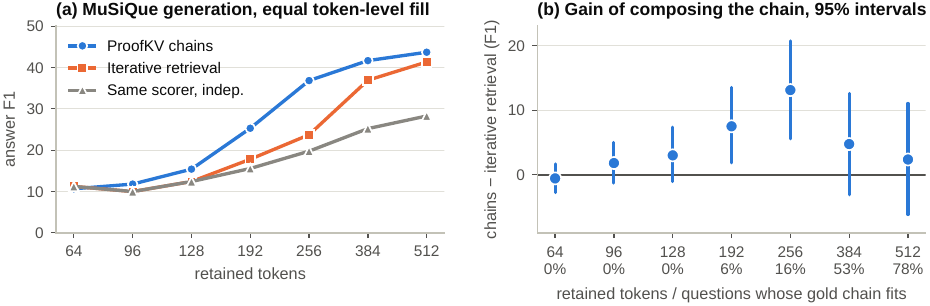}
  \caption{\textbf{Where composing the chain pays} (MuSiQue, $n{=}128$,
  Qwen2.5-7B; all selectors fill the budget at token level). (a)~Answer F1 as
  the budget grows. (b)~Gain of \proofkv chains over iterative retrieval with
  95\% intervals: it peaks where the gold chain is longer than the budget, and
  the two selectors meet once most chains fit.}
  \label{fig:budget-regime}
\end{figure*}

\paragraph{Chains versus iterative retrieval.}
A natural alternative builds the set hop by hop: retrieve the best span, append
it to the question, and retrieve again. We implemented this with our own
start-span head, with no candidate graph and no completeness objective, for up
to four hops. Composing the chain pays most where evidence is deep or memory
is tight. On PCR, chains lead at three and four hops (35.1 vs.\ 32.5 and 22.8
vs.\ 18.5), and the two selectors are close at two hops (61.0 vs.\ 62.2) and
overall (46.0 vs.\ 45.0 at 512 tokens). On MuSiQue generation, where gold chains average 372 tokens,
chains gain 7.5 F1 at 192 tokens (95\% CI $[1.8,13.5]$) and 13.1 at 256
($[5.5,20.7]$) over the retriever under the same token-level fill, and 8.1 at
256 over its stronger ordering ($[1.0,15.4]$). On the questions whose gold
chain exceeds the budget, the 256-token gain is 14.0 ($[5.4,22.4]$); on
four-hop questions it is 23.6 ($[9.0,39.3]$). At 384 and 512 tokens, where most
gold chains fit, the two selectors are on par (Figure~\ref{fig:budget-regime};
Appendix~\ref{app:iterative}). A retriever commits to one span at a time; a
chain is scored as a whole before any byte is spent, which matters most when
only one complete chain can be afforded.

\subsection{Matched Comparisons on Five Tasks}

\begin{table*}[t]
  \centering
  \small
  \resizebox{0.92\textwidth}{!}{\input{tables/contract_transparent.tex}}
  \caption{\textbf{Five-task structured-QA suite} (macro F1; 46 held-out
  examples per task; identical examples for both decoders). Compact columns
  share the displayed total-KV cap. LLMLingua-2 sees the same text and keeps
  exactly as many tokens as \proofkv; Root shares \proofkv's scorer but ranks
  spans independently; StreamingLLM, SnapKV, PyramidKV, and ChunkKV evict after
  a full prefill.}
  \label{tab:contract-primary}
\end{table*}

Table~\ref{tab:contract-primary} lists every baseline. \proofkv is the best
compact method in all six model--budget rows. At 512 tokens on Qwen2.5-7B it
reaches 39.4 F1: within 1.9 of Full, and 17.8 above the strongest eviction
baseline.

Three paired endpoints separate the sources of this gain
(Appendix Table~\ref{tab:contract-endpoints}). With scorer, prompt, decoder,
and cap held fixed, composing chains instead of ranking start spans gains 13.32
F1 (95\% CI $[11.76,14.92]$, Holm $p{=}4.0{\times}10^{-5}$). Against LLMLingua-2
with zero difference in retained tokens on every example, the gain is 19.33
($[17.64,21.05]$, $p{=}2.0{\times}10^{-5}$). On Qasper and MultiFieldQA, which
the scorer never saw and which are segmented without any task parser, the gain
over Root is 7.46 ($[5.23,9.71]$, Holm $p{=}4.0{\times}10^{-5}$). On
Qwen2.5-14B, with no change to the scorer or thresholds, the gains are 15.55
over Root and 20.86 over LLMLingua-2 (Appendix Table~\ref{tab:qwen14b-scale}).

\subsection{Long Packed Contexts}

\begin{table*}[t]
  \centering
  \small
  \input{tables/packed_all.tex}
  \caption{\textbf{HotpotQA packed to long contexts} ($n{=}128$ per row,
  Qwen2.5-7B, 8\% nominal budget; F1). KV\% is the share of prompt tokens that
  \proofkv retains after deduplication. The added documents are unrelated to
  the question (original runs), the pages most similar to it under TF-IDF, or
  pages that mention its entities; the same 128 questions are used throughout.
  $\Delta$ is the paired difference to Full.}
  \label{tab:packed}
\end{table*}

A compact chain can beat keeping everything (Table~\ref{tab:packed}, top block). At 8k,
\proofkv reaches 71.9 F1 with 4.2\% of the prompt, against 62.8 for Full and
61.7 for an entity graph that uses the whole 8\%. As the context grows to 16k
and 32k, the selected chain stays near 340 tokens, so its share falls to 2.1\%
and 1.1\% while F1 stays at 73.3 and 69.3; Full falls to 57.8 and 53.1. Across
three packing seeds the gain over Full is 9.2, 9.9, and 18.6 F1, with a
question-clustered mean of $+12.5$ (95\% CI $[6.6,18.5]$,
$p{=}6.5{\times}10^{-5}$).

\paragraph{Related distractors.}
Unrelated filler may flatter any selector that denoises, so we replaced it
(lower blocks of Table~\ref{tab:packed}). With the pages most similar to the question
under TF-IDF, as in HotpotQA's own distractor setting, the margin over Full is
$+12.3$, $+11.2$, and $+19.3$ F1 at 8k/16k/32k; with pages that mention the
question's entities it is $+10.9$ and $+15.0$ at 16k and 32k. The added pages
are 13--50 times more similar to the question than the unrelated ones, and the
selected chain still occupies 1.0--4.2\% of the prompt. \proofkv remains the
best method in all nine rows and stays ahead of Full at every length.

\paragraph{Exact budgets.}
At fixed budgets on unpacked HotpotQA, \proofkv leads the official CompressKV
by 9.6 and 10.6 F1 at 256 and 512 tokens (95\% CIs $[1.9,17.3]$ and
$[2.3,18.9]$), and the two are level at 128 (61.3 vs.\ 61.5;
Appendix~\ref{app:baseline-contracts}).

\subsection{Removing One Link}
\label{sec:mechanism}

If complete chains are what the decoder needs, breaking one should hurt even
when nothing else changes. Figure~\ref{fig:evidence}(c) holds retained memory
at exactly 512 tokens and removes the middle span of each selected chain,
refilling the freed bytes. The loss is 10.6 F1 on the original MuSiQue slice
(95\% CI $[4.5,17.0]$) and 10.7 on all 372 MuSiQue questions ($[7.2,14.2]$);
15.6 on HotpotQA paragraphs ($[7.9,23.2]$); 11.5 on HotpotQA sentences
($[5.3,17.9]$); and 13.9 on 2WikiMultiHopQA ($[8.1,20.0]$). Every interval
excludes zero, across three datasets and two span granularities.

\begin{table}[t]
  \centering
  \small
  \resizebox{\columnwidth}{!}{\input{tables/link_musique.tex}}
  \caption{\textbf{MuSiQue: F1 lost under each equal-byte intervention}, on the
  original 128 questions and on all 372.}
  \label{tab:link-musique}
\end{table}

On MuSiQue, damaging the links instead of removing a span tells the same story
(Table~\ref{tab:link-musique}). In the original run the selected chains reach
34.8 F1, and shuffling link targets, drawing links at random, and removing the
middle span cost 13.5, 10.8, and 11.4 F1
(Appendix Table~\ref{tab:appendix-topology}); the re-decoding used for the
extension reproduces these within a point. Over 372 questions the three losses
are 9.0 ($[4.9,13.1]$), 7.5 ($[3.1,11.9]$), and 10.7 ($[7.2,14.2]$), and they
are stable across attention backends (Appendix~\ref{app:replication}). All arms hold the same number of tokens and
run the same decoder; what changes is whether the retained spans still form the
chain.

The compressor comparison of Figure~\ref{fig:evidence}(a) is the same fact seen
from the other side. SnapKV and PyramidKV keep tokens from every gold span of
all 128 questions, and 90.5\% of gold tokens survive in at least one of the 112
layer--head caches. But the caches disagree: an average head holds 18.1\% of
the gold tokens, and no head holds a complete gold chain for any question. The
answers reach 14.3 and 13.9 F1. \proofkv keeps fewer gold tokens (65.1\%) in
one selection shared by all layers, retains a complete chain for 42.2\% of the
questions, and reaches 34.0 (Appendix~\ref{app:premise}). What counts is not
how many evidence tokens survive somewhere, but whether one consistent memory
holds every link.

\subsection{Margin Routing}
\label{sec:routing-results}

On 768 held-out question--length pairs from MuSiQue and 2WikiMultiHopQA, the
frozen router retains 7.23\% of the prompt on average and improves on each
fixed alternative: $+2.27$ F1 over the entity graph (95\% CI $[0.80,3.80]$),
$+4.97$ over Root ($[1.94,8.02]$), $+3.50$ over always using chains
($[0.72,6.28]$), and $+3.15$ over Full ($[0.07,6.20]$), all significant after
Holm correction. Its gain over the chain selector grows with length, from 2.01
at 8k to 3.83 at 16k and 4.66 at 32k. On the second interval, budgets of 4/8/12\% retain
3.55/7.19/10.91\% and reach 33.16/37.79/40.97 F1; all nine comparisons with the
fixed compact selectors are positive, and the curve-level gain over the entity
graph is $+4.97$ ($[1.74,8.65]$, Holm $p{=}.018$;
Appendix~\ref{app:evidencepack}).

\subsection{Serving and Reuse}

With a shared Evidence Index, end-to-end speedup over Full, including query
scoring and chain selection, is 1.16--1.84$\times$ across four context and
output regimes. The gain depends on reuse, which is the workload
\proofkv is designed for: document QA sessions, multi-turn assistants, and
batch analytics over one document. When the index is
built for a single question, the speedup is 0.71--0.99$\times$; from the
measured components, every regime breaks even at the second question
(1.02--1.07$\times$ at $Q{=}2$) and reaches 1.14--1.54$\times$ at $Q{=}8$
(Appendix Table~\ref{tab:reuse-q}). On an 11k-token document the index takes
675.8\,ms to build once (84.5\,ms per question at eight questions), and
sixteen questions together select 14.2\% of the context
(Appendix Table~\ref{tab:multiquery}). With routes compiled in advance, the paged
backend reaches 3.39$\times$ throughput at 256 output tokens with 15.29$\times$
less active KV.

\section{Conclusion}

For questions that need a chain of evidence, the unit that should survive
compression is the chain. Three results point the same way. Composing chains
over a reusable index, with the scorer held fixed, lifts complete-chain
retention from 27.0\% to 46.0\% on a held-out test. The decoder answers better
from that selection than from the same number of independently ranked or
compressed tokens, by double-digit F1 on two decoders and a 14B model. And
removing a single link at equal bytes costs 10.6--15.6 F1 on all three
datasets. Iterative retrieval marks where composition matters most: with deep
chains and scarce memory, deciding on the whole chain before spending any byte
is what pays. Because the index is built once per document, the selection also
becomes an end-to-end speedup from the second question on.

\section*{Limitations}

\proofkv is designed for structured-evidence workloads, where a short chain of
spans determines the answer and can be identified from text before prefill. Our
evaluation covers English multi-hop and document QA with 7B--14B open decoders;
summarization, free-form generation, and code would need their own definition
of an evidence unit and of completeness, which we leave to future work, as we do
multilingual documents, tables, and larger decoders.

The serving gains assume that a document is queried more than once: the index
is an investment that pays off from the second question, and timings are from
one H100 and one vLLM configuration. The router's threshold was selected for
Qwen2.5 on MuSiQue and 2WikiMultiHopQA and should be re-selected on held-out
data for a new decoder family.

Two directions follow directly from our analysis. The oracle-gap decomposition
locates most remaining headroom in link scoring, so a stronger scorer should
translate into retained chains without changes elsewhere. And spans are a
convenient unit, not necessarily the smallest one: selecting within spans would
let more links fit under the same budget.

\section*{Ethical Considerations}

\proofkv changes which source spans reach the decoder. A wrong selection can
omit qualifying evidence, so deployed systems should expose the selected spans,
keep source provenance, and fall back to broader context or human review for
high-stakes decisions. The selector and decoder inherit the biases of their
training data and pretrained representations. The study uses public QA
benchmarks and open models under their research licenses and introduces no new
personal data or human annotation; our release preserves those licenses.

\bibliography{references}

\appendix
\input{appendix}

\end{document}

%% file: tables/checkpoints.tex
\begin{tabular}{@{}p{0.26\columnwidth}p{0.68\columnwidth}@{}}
\toprule
Checkpoint & Results \\
\midrule
MuSiQue replay (v6) & Held-out MuSiQue selector test and its analyses (Fig.~\ref{fig:evidence}b; gap decomposition; iterative retrieval); MuSiQue generation matrices \\
\addlinespace[2pt]
Final ($\alpha{=}0.90$) & Five-task suite, 14B transfer, packed contexts and distractors, equal-byte interventions, compressor comparison (Fig.~\ref{fig:evidence}a,c), routing, serving, decoder transfer \\
\addlinespace[2pt]
Mixed replay (v3b) & Development only: generated-chain depth curve and dense-core sweep (App.~\ref{app:topology}) \\
\bottomrule
\end{tabular}

%% file: tables/oracle_gap.tex
\begin{tabular}{@{}lr@{}}
\toprule
Held-out MuSiQue test, 512 tokens ($n{=}500$) & Questions (\%) \\
\midrule
Complete gold chain retained & 46.0 \\
\addlinespace[2pt]
Gold link under-scored by the scorer & 16.2 \\
Start or end span excluded by the search gate & 10.0 \\
Complete chain found but outranked & 3.4 \\
Gold link absent from the candidate graph & 2.0 \\
Pruned by the beam & 1.6 \\
Link predicted in the wrong direction & 0.2 \\
Wrong relation label & 0.0 \\
\addlinespace[2pt]
Gold chain does not fit the budget & 20.6 \\
\bottomrule
\end{tabular}

%% file: tables/contract_transparent.tex
\begin{tabular}{llrrrrrrrr}
\toprule
Model & KV cap & Full & StreamingLLM & SnapKV & PyramidKV & ChunkKV & LLMLingua-2 & Root & \proofkv \\
\midrule
Qwen2.5--7B & 128 & 41.3 & 17.0 & 16.4 & 15.9 & 16.3 & 7.3 & 14.1 & \textbf{29.6} \\
 & 256 & 41.3 & 18.3 & 18.9 & 19.3 & 18.7 & 8.0 & 15.7 & \textbf{36.9} \\
 & 512 & 41.3 & 18.3 & 21.2 & 21.6 & 20.7 & 10.3 & 16.3 & \textbf{39.4} \\
\midrule
Mistral--7B v0.2 & 128 & 31.9 & 13.4 & 13.9 & 14.0 & 13.5 & 9.4 & 15.3 & \textbf{18.6} \\
 & 256 & 31.9 & 12.9 & 12.6 & 12.6 & 13.0 & 10.8 & 15.9 & \textbf{23.1} \\
 & 512 & 31.9 & 13.8 & 15.8 & 15.6 & 14.0 & 12.0 & 16.6 & \textbf{26.3} \\
\bottomrule
\end{tabular}

%% file: tables/packed_all.tex
\begin{tabular}{@{}llrrrrrrr@{}}
\toprule
Added documents & Length & Full & Entity graph & \proofkv{} & KV\% & Oracle & $\Delta$ Full & 95\% CI \\
\midrule
Unrelated & 8k & 62.8 & 61.7 & \textbf{71.9} & 4.2 & 82.2 & $+9.2$ & -- \\
 & 16k & 57.8 & 59.6 & \textbf{73.3} & 2.1 & 82.5 & $+15.5$ & -- \\
 & 32k & 53.1 & 53.6 & \textbf{69.3} & 1.1 & 80.5 & $+16.3$ & -- \\
\addlinespace[2pt]
Highest TF-IDF similarity & 8k & 51.0 & 51.8 & \textbf{63.3} & 4.0 & 82.0 & $+12.3$ & $[5.1,19.9]$ \\
 & 16k & 50.1 & 51.3 & \textbf{61.3} & 2.0 & 80.1 & $+11.2$ & $[2.9,19.4]$ \\
 & 32k & 45.3 & 54.3 & \textbf{64.6} & 1.0 & 80.2 & $+19.3$ & $[11.9,26.8]$ \\
\addlinespace[2pt]
Same entities & 8k & 64.0 & 58.1 & \textbf{68.5} & 4.2 & 79.8 & $+4.5$ & $[-3.0,12.2]$ \\
 & 16k & 54.5 & 58.4 & \textbf{65.4} & 2.1 & 83.0 & $+10.9$ & $[2.7,19.0]$ \\
 & 32k & 52.4 & 55.1 & \textbf{67.4} & 1.1 & 80.4 & $+15.0$ & $[7.5,22.7]$ \\
\bottomrule
\end{tabular}

%% file: tables/link_musique.tex
\begin{tabular}{@{}lrrr@{}}
\toprule
MuSiQue intervention & $n{=}128$ & $n{=}372$ & 95\% CI ($n{=}372$) \\
\midrule
Link targets shuffled & $12.7$ & $9.0$ & $[4.9,13.1]$ \\
Random links & $10.3$ & $7.5$ & $[3.1,11.9]$ \\
Middle span removed & $10.6$ & $10.7$ & $[7.2,14.2]$ \\
\bottomrule
\end{tabular}

%% file: appendix.tex
\section{Reproducibility Protocol}
\label{app:protocol}

\subsection{Information Access}

\proofkv selects visible text before prefill. At selection time it may read
document text, question text, span boundaries, token offsets, query-agnostic
lexical cues, and predicted candidate links. It may not read the gold answer,
gold supporting-fact labels, full-context outputs, generated text, decoder
logits, hidden states, or decode-time attention. Supporting facts are used only
to construct training labels and to compute proof-complete recall (PCR) after a
selection has been fixed. The compiler gathers the selected input IDs, restores
their original position IDs, and runs prefill over those positions only; it
does not first compute and then evict a full-request KV cache.

This specifies what every stage can see. The Evidence Index is query-agnostic.
Start, end, and link scores depend on the question but not on the decoder. The
compiler receives predicted proofs, byte costs, and the budget. Generation is
the first point at which the selected text enters the language model. The
same-scorer control (Root) and LLMLingua-2 therefore see exactly the
information \proofkv sees and use the same compact prefill. StreamingLLM,
SnapKV, PyramidKV, and ChunkKV instead see the full prompt during prefill and
are matched to \proofkv on the final KV cap. We report the two settings side by
side and label them.

\subsection{Selection Policy}

All held-out and downstream runs use one policy
(Table~\ref{tab:policy-hyperparameters}): 32 candidate spans, a four-span dense
core, link batches of 256, 16 start spans, beam width 8, at most 8 links per
proof, at most 8 proofs, and the bounded score of
Equation~\ref{eq:pathscore}. A link is kept when its predicted label is not
\textsc{none} and its probability is at least 0.35; a proof needs at least two
spans and an end-span probability of at least 0.20. The selector unions
complete proofs with four sink tokens and a recent tail, and overlap is
deduplicated before the byte cost is computed. No result selects a policy
separately for a test set, decoder, context length, or packing seed: Qwen2.5,
Qwen3, and both Mistral versions replay the same selections.

\subsection{Data Separation}

Training draws from the training splits of HotpotQA, 2WikiMultiHopQA, and
MuSiQue and from generated chains. HotpotQA validation and MuSiQue development
determine the checkpoint interpolation and the policy. The held-out selector
result is a single evaluation of the MuSiQue-replay checkpoint on the 500
MuSiQue test questions of the IRCoT subsample
\citep{trivedi-etal-2023-interleaving}; neither that checkpoint nor its policy
changed afterwards. The MuSiQue generation matrix uses 128 of these questions.
The equal-byte interventions use a further 128 that exclude every question of
the generation matrix, and their extension adds the remaining 244. The routing
threshold is selected and evaluated on separate intervals of the same file,
packed to 8k--32k tokens. The five-task suite uses frozen LongBench indices
1--46 for each task.

Packed HotpotQA experiments use validation questions with other documents as
distractors. The three packing seeds change document order and composition
while preserving the question, so clustered inference treats the question, not
each packing, as the independent unit.

\subsection{Generation and Statistics}

The main Qwen experiments use BF16 weights, FlashAttention-2
\citep{dao2024flashattention2}, seed 17, greedy decoding, and deterministic
prompt construction on an NVIDIA H100. Packed contexts use seed 911 unless a
seed is shown. The follow-up analyses of Appendix~\ref{app:followup} and the 14B
transfer were decoded on an NVIDIA A100 with PyTorch scaled-dot-product
attention; the same selections decode to within one F1 point across the two
setups (34.0 vs.\ 34.8 for the selected chains on the intervention slice), and
every comparison is made within one setup.

Answer quality is token-level F1 and exact match. Per-example comparisons use
10,000 paired bootstrap samples and paired sign-flip tests. Differences and
intervals are computed from unrounded per-example values; displayed component
scores are rounded independently. The packing-seed analysis uses 200,000
question-clustered bootstrap and sign-flip samples, and serving intervals use
paired bootstrap resampling over 80 matched batches. Every comparison is paired
at its natural unit: selector tests pair the same question and budget,
downstream tests the same prompt, budget, and decoder, and systems tests the
same selection hash and batch. We report absolute performance together with
paired differences.

\subsection{Physical Cost Accounting}

Logical token retention and physical memory are separate fields. A selection
counts retained prompt positions after deduplication. Physical BF16 cost is
computed from retained positions, KV heads, head dimension, layers, and element
width; paged experiments additionally count page rounding and decode growth. A
baseline is called physically compressed only when its runner materializes a
smaller resident tensor or a smaller active page set. Methods that report a
logical pruning ratio while keeping the dense tensor resident are accuracy
baselines, not systems baselines.

The systems experiments use one NVIDIA H100 NVL with 94\,GB of memory.
Selector-inclusive measurements compare selections compiled in advance, a
reusable document index, and an index built for each question. The vLLM backend
experiment measures the separate ceiling of an already compiled selection, which
shows where selection time is paid and where it is amortized.

\section{Front End and Supervision}
\label{app:frontend}

This appendix specifies the parts of \proofkv that determine the candidate
graph and the training signal: segmentation, cue extraction, candidate links,
label derivation, and the loss of Equation~\ref{eq:loss}.

\paragraph{Segmentation.}
For HotpotQA and 2WikiMultiHopQA a span is an annotated sentence; for MuSiQue it
is one of the 20 paragraphs of a question. For the five-task suite, where no
annotation is used, the context is split at sentence-final punctuation and line
breaks, and any piece longer than 900 characters is cut at a space. Every
character of the context belongs to exactly one span.

\paragraph{Cue extraction.}
Cues are extracted per span with regular expressions and no external tagger:
entity strings (runs of up to five capitalized tokens, lower-cased), four-digit
years, variable-like tokens, terms followed by a defining verb (\emph{is},
\emph{are}, \emph{means}, \emph{refers to}, \emph{is called}), content words of
at least three characters outside a stop list, and three flags for negation,
state change, and causal markers. The span embedding $\phi_i$ is a
64-dimensional signed hash of its content words with logarithmic term weights,
normalized to unit length.

\begin{table}[t]
  \centering
  \small
  \resizebox{\columnwidth}{!}{\input{tables/candidate_rules.tex}}
  \caption{\textbf{Candidate-link rules}, applied in this order to every ordered
  pair of spans; the first rule that fires decides the label. $k$ is the number
  of shared cues. Priors are capped at 0.95, 0.95, 0.92, 0.92, 0.86, 0.90, and
  0.78, and a link is kept when its prior is at least 0.20. The label set also
  contains \emph{table join}, which is reserved for tabular inputs and is not
  proposed for plain text.}
  \label{tab:candidate-rules}
\end{table}

\paragraph{Candidate links.}
Table~\ref{tab:candidate-rules} gives the complete rule set. The rules are
symmetric in what they test but are applied to ordered pairs, so both directions
of a pair are proposed and the scorer decides direction. The priors rank
candidate links inside the index; at query time the learned link probability
replaces them.

\paragraph{From supporting facts to labeled chains.}
The datasets annotate supporting spans but not chains or relation labels. We
derive them as follows. The \emph{end} span is the gold span that contains the
answer string (the last gold span in document order if none does). The
\emph{start} span is the annotated first hop when the dataset provides hop
annotations, and otherwise the gold span ranked highest by BM25 against the
question. The remaining gold spans are ordered by hop annotation when available
and by document order otherwise. Consecutive spans in this order are the
positive directed links. When a question admits more than one ordering of its
supports, this procedure fixes one of them; the alternative chains found at
inference are handled by the OR in Equation~\ref{eq:andor}. Each positive link
takes the label that the query-agnostic index assigns to that ordered pair, the
most probable candidate if several exist, and \emph{lexical bridge} if the index
proposes none. Relation labels are therefore derived, not annotated.

\paragraph{Negatives and inputs.}
Link negatives are the reversed gold link (for chains with an explicit
direction), a shortcut between spans of two different proofs, a pair with
correct endpoints and a wrong middle, and a correct end span reached from a
wrong source. Start-span negatives are gold spans that are not the start,
spans ranked highly by BM25, and random spans; end-span negatives mix the other
gold spans with unrelated spans. The three heads read
``\texttt{[ROOT] Question: $q$ [EVIDENCE] $s$}'',
``\texttt{[TERMINAL] Question: $q$ [EVIDENCE] $s$}'', and
``\texttt{[EDGE] Question: $q$ [SOURCE] $s_i$ [TARGET] $s_j$}''.

\paragraph{Loss terms.}
Let $y\in\{0,1\}$ be a start or end label, $p$ the corresponding sigmoid
probability, and $\mathcal B^{+}$, $\mathcal B^{-}$ the positive and negative
items of a batch $\mathcal B$. For the start head,
\begin{equation}
\begin{aligned}
\mathcal L^{\mathrm{start}}={}&\mathrm{BCE}(p,y)
-\frac{\lambda_p}{|\mathcal B^{+}|}\sum_{i\in\mathcal B^{+}}\log p_i\\
&+\frac{\lambda_b}{128\,|\mathcal B^{-}|}\sum_{i\in\mathcal B^{-}}p_i\,c_i\\
&+\frac{\lambda_c}{|\mathcal B|}\sum_{i\in\mathcal B}(p_i-y_i)^2 ,
\end{aligned}
\end{equation}
where $c_i$ is the length of span $i$ in tokens. The end head uses the same
expression without the byte term. For the link head, let $z$ be the nine-way
label (0 for \textsc{none}) and $\pi$ the softmax output:
\begin{equation}
\begin{aligned}
\mathcal L^{\mathrm{link}}={}&\mathrm{CE}(\pi,z)
-\frac{\lambda_p}{|\mathcal B^{+}|}\sum_{i\in\mathcal B^{+}}\log \pi_{i,z_i}\\
&+\frac{\lambda_c}{|\mathcal B|}\sum_{i\in\mathcal B}\bigl(1-\pi_{i,0}-\ind[z_i>0]\bigr)^2 .
\end{aligned}
\end{equation}
In Equation~\ref{eq:loss}, $\mathcal L_{\mathrm{start}}$,
$\mathcal L_{\mathrm{end}}$, and $\mathcal L_{\mathrm{link}}$ are the
cross-entropy terms, $\mathcal L_{\mathrm{proof}}$ collects the three
positive log-probability terms, $\mathcal L_{\mathrm{bytes}}$ is the byte term
of the start head, and $\mathcal L_{\mathrm{cal}}$ collects the three squared
errors. Each batch contains items of one head, and the head losses are averaged
over batches.

\begin{table}[t]
  \centering
  \small
  \input{tables/training_hparams.tex}
  \caption{\textbf{Scorer training settings}, identical for every replay
  stage.}
  \label{tab:training-hparams}
\end{table}

\paragraph{Optimization and interpolation.}
Table~\ref{tab:training-hparams} lists the optimizer settings. The final
checkpoint is a linear interpolation of all parameters of the mixed-replay
checkpoint (v3b) and the last-stage checkpoint (v8) with weight 0.90 on the
latter, selected by the sweep in Appendix~\ref{app:training}.

\paragraph{Score priors.}
The per-link prior $\gamma=\exp(-0.04)$ in Equation~\ref{eq:pathscore} is a
linear length penalty in log space. Candidate proofs are ranked for selection
by $P(p)\,(1+0.05\,(|p|-1))$, a mild preference for longer complete chains.
The factor 0.55 on contradiction links applies only when the question contains
no negation word. These constants are fixed across all experiments.

\section{Training Curriculum and Model Selection}
\label{app:training}

\subsection{Replay Curriculum}

The scorer is a MiniLM-L12-H384 encoder with start, end, and nine-way link
heads. Training proceeds as a sequence of replay stages, not a single pooled
pass. Generated chains first establish direction and chain structure (v3a).
Mixed natural replay restores lexical and entity variation (v3b). MuSiQue
replay increases compositional depth (v6); balanced replay equalizes task
exposure (v7); the final HotpotQA-focused stage improves decoder-facing
selection (v8). The final checkpoint interpolates the mixed-replay and last
weights, which keeps the chain structure learned early while recovering
natural-QA accuracy.

\begin{table*}[t]
  \centering
  \small
  \input{tables/training_stages.tex}
  \caption{\textbf{Complete scorer curriculum.} ``Examples'' sums the natural
  and generated examples in a stage; ``items'' counts start, end, positive
  link, and hard-negative training instances.}
  \label{tab:training-stages}
\end{table*}

Table~\ref{tab:training-stages} gives the complete trajectory. The first stage
contains 775,886 decisions from 8,000 generated examples. Mixed replay expands
this to 958,674 decisions, including 8,000 HotpotQA and 8,000 2WikiMultiHopQA
examples. MuSiQue, balanced, and HotpotQA-focused replay then shape the
natural-task frontier. These are successive checkpoints, not independent seeds;
the interpolation sweep below is the model-selection experiment.

\subsection{Hard-Negative Structure}

Link supervision distinguishes a directed relation from four plausible
alternatives: a reversed gold link, a shortcut across two valid proofs, correct
endpoints connected through a wrong middle, and a correct end span reached from
a wrong source. The mixed stage alone includes 61,102 positive and 61,102
reversed links, 18,542 cross-proof shortcuts, 285,181 wrong-middle links, and
171,831 wrong-source links.

This construction makes topic matching insufficient. A reversed link shares
both endpoints with the positive; a wrong-middle chain can contain all the
right entities; a cross-proof shortcut can be coherent while breaking
compositional order. The scorer must therefore learn direction, role, and
compatibility with the whole question-conditioned chain.

\begin{table*}[t]
  \centering
  \small
  \input{tables/component_metrics.tex}
  \caption{\textbf{Component metrics of the final checkpoint.} Values are
  percentages; FPR is measured at the decision threshold.}
  \label{tab:component-metrics}
\end{table*}

On HotpotQA validation, start, end, and link AUROC are 92.1, 89.9, and 94.7
(Table~\ref{tab:component-metrics}). The link result matters most: candidate
generation already exposes co-occurring or lexically related spans, so a high
score requires telling a valid directed transition from a plausible distractor.
The link head reaches 72.6 label accuracy on positive links even though they
are only 7.9\% of its evaluation items. On held-out generated chains, link F1
is 99.3 and AUROC 99.97.

\subsection{Checkpoint Interpolation}

\begin{figure*}[t]
  \centering
  \includegraphics[width=\textwidth]{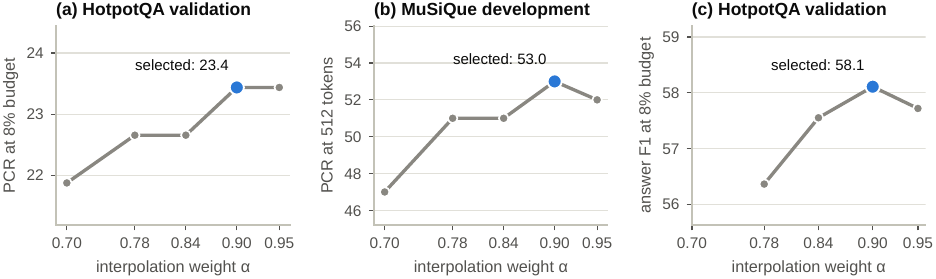}
  \caption{\textbf{Checkpoint selection} uses two selector gates (a, b) and one
  decoder-facing gate (c), all on development data. The weight 0.90 is best on
  all three; the downstream gate was not run for $\alpha{=}0.70$.}
  \label{fig:checkpoint-selection}
\end{figure*}

\begin{table}[t]
  \centering
  \small
  \resizebox{\columnwidth}{!}{\input{tables/interpolation.tex}}
  \caption{Five-point interpolation sweep. ``Gate-excluded'' marks the
  downstream run skipped after the first selector gate.}
  \label{tab:interpolation}
\end{table}

Figure~\ref{fig:checkpoint-selection} and Table~\ref{tab:interpolation} give the
complete sweep. Weight 0.70 reaches 47 PCR on MuSiQue development and is
stopped before the downstream gate. Weights 0.78 and 0.84 reach 51 PCR; 0.90
reaches 53 and the best HotpotQA F1 (58.1); 0.95 falls to 52 PCR and 57.7 F1.
The 0.90 checkpoint is therefore selected by a joint structural and
decoder-facing criterion on development data.

\section{Downstream Budget Matrices and Coverage}
\label{app:downstream-matrices}

\begin{figure*}[t]
  \centering
  \includegraphics[width=\textwidth]{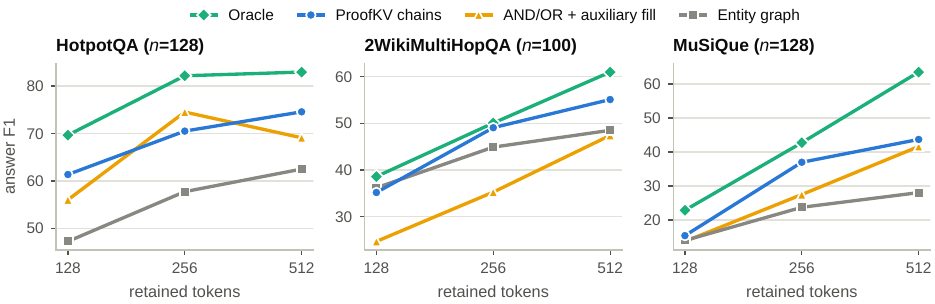}
  \caption{\textbf{Fixed-token curves on three multi-hop datasets}
  (Qwen2.5-7B). \proofkv chains improve monotonically with budget and stay
  close to the oracle on 2WikiMultiHopQA. Auxiliary filling helps at the
  intermediate HotpotQA budget; complete chains are best at 512 tokens.}
  \label{fig:downstream-landscape}
\end{figure*}

In the tables of this appendix, ``paths'' denotes the score-ordered union of
proofs and ``AND/OR+aux'' the AND/OR selection with remaining bytes filled by
start-ranked spans. Figure~\ref{fig:downstream-landscape} summarizes the three
matrices.

\subsection{HotpotQA}

\begin{table*}[t]
  \centering
  \small
  \input{tables/matrix_hotpot.tex}
  \caption{\textbf{Qwen2.5 HotpotQA budget matrix} ($n{=}128$). Fixed-token
  rows contain five compact selectors; ratio rows add Full as the sixth.
  Path KV\% is actual retention after overlap and deduplication.}
  \label{tab:matrix-hotpot}
\end{table*}

At 128 tokens (Table~\ref{tab:matrix-hotpot}), chains reach 61.3 F1 and already use almost the entire cap. At
256 tokens, AND/OR with auxiliary filling reaches 74.5, 4.0 points above chains
alone. At 512 tokens, chains reach 74.6 while auxiliary filling gives 69.1:
individually relevant extra spans help at one capacity and interfere once the
chains are complete, which is why the packed-context results use chains only
(Appendix~\ref{app:negative-branches}).

Ratio budgets tell the same story in a prompt-normalized coordinate system.
Actual retention stays below the nominal cap because the compiler stops when no
further complete proof is available: the byte constraint is a ceiling, not a
target to fill.

\subsection{2WikiMultiHopQA}

\begin{table*}[t]
  \centering
  \small
  \input{tables/matrix_2wiki.tex}
  \caption{\textbf{Qwen2.5 2WikiMultiHopQA development matrix} ($n{=}100$).
  Fixed-token rows contain five compact selectors; ratio rows add Full as the
  sixth.}
  \label{tab:matrix-2wiki}
\end{table*}

2WikiMultiHopQA supplies explicit bridge chains and is a clean development
check for composition. At 256 tokens (Table~\ref{tab:matrix-2wiki}), chains reach 49.0 F1, against 44.9 for
the entity graph and 35.3 for AND/OR with auxiliary filling. The compact oracle
reaches 50.0, one F1 point above predicted chains at this budget. At 512
tokens, chains reach 55.1 and the oracle 61.0.

\subsection{MuSiQue Downstream Generation}

\begin{table*}[t]
  \centering
  \small
  \input{tables/matrix_musique.tex}
  \caption{\textbf{Qwen2.5 MuSiQue generation matrix} on 128 questions of the
  held-out test, with the MuSiQue-replay checkpoint
  (Table~\ref{tab:checkpoints}). Fixed-token rows contain five compact
  selectors; ratio rows add Full as the sixth.}
  \label{tab:matrix-musique}
\end{table*}

MuSiQue is the hardest downstream matrix (Table~\ref{tab:matrix-musique}). At 256 tokens, chains reach 37.0 F1
against 23.7 for the entity graph; at 512, 43.7 against 28.1. The oracle rises
from 42.7 to 63.5. The selector-only $n{=}500$ result isolates chain retention
from decoder behavior; this $n{=}128$ matrix verifies that the retained chains
also improve generation.

\section{Selector Results and Chain Structure}
\label{app:topology}

\subsection{Held-Out Selector Results}

\begin{table}[t]
  \centering
  \small
  \resizebox{\columnwidth}{!}{\input{tables/selector.tex}}
  \caption{Held-out MuSiQue test PCR ($n{=}500$). Budgets are exact retained
  prompt-token counts.}
  \label{tab:appendix-selector}
\end{table}

At 512 tokens (Table~\ref{tab:appendix-selector}), the chain union reaches 46.0
PCR and AND/OR 46.2, while BM25,
the hybrid reranker, and similarity propagation reach 11.6, 10.4, and 6.2. The
hybrid reranker fuses the BM25 rank and the hashed-embedding rank by reciprocal
rank with a small bonus for title overlap. The same scorer ranking spans
independently reaches 27.0. A single chain reaches 31.6, so alternative proofs
add 14.4 points. The oracle reaches 79.4: 20.6\% of gold chains do not fit the
budget, and Appendix~\ref{app:oracle-gap} decomposes the remaining 33.4 points.

The similarity graph propagates relevance over span-similarity edges. It is a
controlled reference, not a reproduction of GraphKV: it keeps graph traversal
and replaces directed learned links with similarity edges. The gap to \proofkv
shows that graph connectivity alone does not compose a chain.

\subsection{Depth on Generated Chains}

\begin{figure*}[t]
  \centering
  \includegraphics[width=\textwidth]{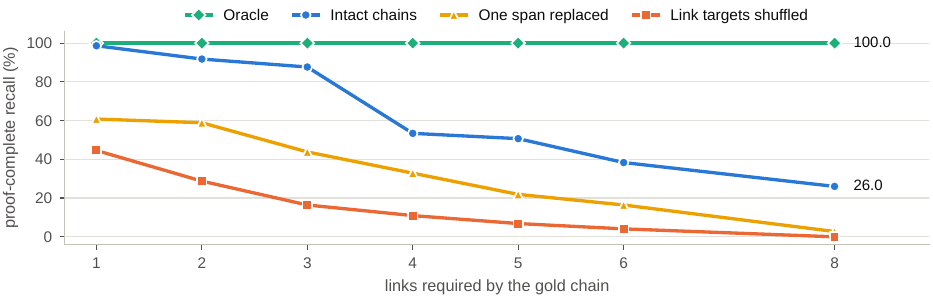}
  \caption{\textbf{PCR by chain depth at 512 tokens} on 512 generated examples,
  with the mixed-replay development checkpoint (v3b). Every gold chain fits the
  cap, so the oracle is at 100 and the curve isolates the difficulty of
  composing deeper chains.}
  \label{fig:topology-depth}
\end{figure*}

\begin{table}[t]
  \centering
  \small
  \resizebox{\columnwidth}{!}{\input{tables/hop_topology.tex}}
  \caption{PCR by number of links at 512 tokens (development checkpoint v3b).}
  \label{tab:hop-topology}
\end{table}

This development experiment (Figure~\ref{fig:topology-depth},
Table~\ref{tab:hop-topology}) was run with the mixed-replay checkpoint (v3b),
the stage from which the final checkpoint is interpolated; it characterizes how
the scorer family behaves as chains get deeper. At one to three links the
intact selection retains 98.6, 91.8, and 87.7 PCR. The curve then decreases to
53.4 at four links and 26.0 at eight. Shuffling link targets falls from 44.6 at
one link to zero at eight, and replacing one chain span by a non-gold span of
the same count falls from 60.8 to 2.7. The oracle stays at 100.0 because the
generator ensures that each gold chain fits the 512-token cap, so the decline
reflects the difficulty of discovering and composing deeper chains, not budget
infeasibility. The corresponding result for the final checkpoint is
Table~\ref{tab:synthetic-topology}.

\subsection{Equal-Byte Interventions on MuSiQue}

\begin{table}[t]
  \centering
  \small
  \input{tables/topology.tex}
  \caption{MuSiQue equal-byte interventions, original run ($n{=}128$, H100).
  Every selection retains exactly 512 tokens.}
  \label{tab:appendix-topology}
\end{table}

The interventions act on the selection, never on the decoder.
\emph{Link targets shuffled} keeps each candidate link's source, label, and
prior but redirects it to a random span before the scorer and the search run.
\emph{Random links} additionally randomizes the labels. \emph{Middle span
removed} deletes the middle span of every selected chain and prevents it from
being re-added. In every arm, bytes left free are filled with spans in a fixed
order that does not depend on gold labels, so all arms retain exactly 512
tokens.

The selected chains reach 34.8 F1. Shuffling link targets loses 13.49 F1
(95\% CI $[6.58,20.72]$, $p{=}9.0{\times}10^{-5}$); random links lose 10.84
($[3.30,18.47]$, $p{=}.0031$); and removing the middle span loses 11.37
($[4.95,17.76]$, $p{=}.00033$). PCR is 42.2 for the selected chains, 17.2 and
18.8 for the two link interventions, and 2.3 once the middle span is removed.
Appendix~\ref{app:replication} repeats the experiment on more questions and
datasets.

\begin{table}[t]
  \centering
  \small
  \resizebox{\columnwidth}{!}{\input{tables/synthetic_topology.tex}}
  \caption{\textbf{Generated chains, final checkpoint} ($n{=}128$). Every
  intervention receives the same 256-token budget.}
  \label{tab:synthetic-topology}
\end{table}

Table~\ref{tab:synthetic-topology} separates completeness from token-level
coverage. AND/OR has lower token recall than the chain union (60.3 vs.\ 62.2)
but higher PCR (69.5 vs.\ 66.4) because it completes alternatives. A selection
with one span replaced retains 49.9\% of gold tokens yet reaches only 22.7
PCR: correct fragments are not necessarily composable evidence.

\subsection{Dense-Core Sweep}

\begin{table}[t]
  \centering
  \small
  \resizebox{\columnwidth}{!}{\input{tables/dense_core.tex}}
  \caption{Dense-core sweep (development checkpoint v3b). PCR and precision are
  percentages.}
  \label{tab:dense-core}
\end{table}

The dense core is the number of highest-scoring spans among which every ordered
pair is scored, regardless of the candidate graph. This sweep (Table~\ref{tab:dense-core}) is the
development experiment that fixed the core at four spans; it was run with the
mixed-replay checkpoint (v3b). Moving from zero to four spans raises HotpotQA
PCR from 18.0 to 26.2 and precision from 54.9 to 61.3. Eight spans add 0.8 PCR
and sixteen give 25.8. PCR on generated chains is unchanged because the
candidate graph already exposes their links. Four is the smallest core that
recovers the natural-data gain.

\section{Follow-Up Analyses}
\label{app:followup}

The analyses in this appendix were run after the main experiments, on an A100
(Appendix~\ref{app:protocol}), with the scorer and policy unchanged. Every
number is recomputed from released per-example records by one script.

\subsection{Do Deployed Compressors Keep the Chain?}
\label{app:premise}

\begin{table}[t]
  \centering
  \small
  \resizebox{\columnwidth}{!}{\input{tables/premise_test.tex}}
  \caption{\textbf{Coverage versus answers} on the MuSiQue intervention slice
  ($n{=}128$, Qwen2.5-7B, 512 tokens). For eviction methods, coverage is
  measured on the union of the 112 layer--head caches: the share of questions
  in which every gold span keeps at least one token, the share of gold tokens
  kept, and the share of questions whose union contains a complete gold chain
  (PCR).}
  \label{tab:premise}
\end{table}

A compressor could, in principle, keep a few tokens of every span of a chain
and so preserve it. Table~\ref{tab:premise} tests this with KVPress
implementations of four methods at 512 tokens per head. SnapKV and PyramidKV
keep tokens from every gold span in all 128 questions, and 90.5\% of all gold
tokens appear in at least one of the 112 layer--head caches; the union of those
caches spans 91\% of the context. Their answers reach 14.3 and 13.9 F1. The
reason is visible per head: an average SnapKV head holds 18.1\% of the gold
tokens, and no head holds a complete gold chain for any question. An attention-based H$_2$O-style policy
behaves the same way (72.5\% of gold tokens, 16.0 F1), and StreamingLLM keeps
only sinks and the recent window. \proofkv keeps fewer gold tokens (65.1\%) in
one selection shared by all layers and heads, retains a complete gold chain for
42.2\% of questions, and answers at 34.0 F1. What matters is not how many
evidence tokens survive somewhere, but whether one consistent memory holds
every link.

The granularity of a link leaves room to grow. A gold-informed reference that
keeps half of every gold paragraph reaches 45.3 F1 at the same 512 tokens
($+11.3$ over the selected chains, 95\% CI $[2.5,20.0]$): once every link is
covered, bytes saved inside a span can be spent on further links. \proofkv's
selection objective applies unchanged to finer units.

\subsection{Removing One Link Across Datasets}
\label{app:replication}

\begin{table*}[t]
  \centering
  \small
  \input{tables/link_replication.tex}
  \caption{\textbf{One link removed at equal bytes} (Qwen2.5-7B, final
  checkpoint, exactly 512 retained tokens in both columns). The middle span of
  each selected chain is removed and the freed bytes are refilled with
  gold-agnostic filler. HotpotQA sentences are HotpotQA validation positions
  2,048--2,175; the paragraph-level sets are the IRCoT subsamples.}
  \label{tab:link-replication}
\end{table*}

\begin{table}[t]
  \centering
  \small
  \resizebox{0.9\columnwidth}{!}{\input{tables/link_backends.tex}}
  \caption{MuSiQue intervention slice: F1 lost under three attention
  backends with identical selections.}
  \label{tab:link-backends}
\end{table}

Table~\ref{tab:link-replication} extends the middle-span intervention of
Appendix~\ref{app:topology} to four more populations. The loss is 10.6 F1 on
the original 128 MuSiQue questions and 10.7 on all 372 (the original slice plus
244 further test questions); 15.6 and 11.5 on HotpotQA at paragraph and
sentence granularity; and 13.9 on 2WikiMultiHopQA. Every interval excludes
zero. On questions for which the selector had composed a chain of at least two
spans, where the intervention has something to remove, the losses are larger.

Table~\ref{tab:link-musique} gives all three interventions on MuSiQue. On the
original slice the A100 re-decoding reproduces the published losses within a
point (12.7, 10.3, 10.6 against 13.5, 10.8, 11.4 on the H100). Over 372
questions the losses are 9.0, 7.5, and 10.7 F1, each with an interval above
zero. Table~\ref{tab:link-backends} repeats the original slice with the flash
kernel, the math kernel, and eager attention: the losses move by about one
point and keep their sign and order of magnitude.

\subsection{Chains and Iterative Retrieval}
\label{app:iterative}

\begin{table}[t]
  \centering
  \small
  \resizebox{\columnwidth}{!}{\input{tables/iterative_selector.tex}}
  \caption{Held-out MuSiQue test ($n{=}500$): PCR of an iterative retriever
  built from \proofkv's start-span head, overall and by number of hops.}
  \label{tab:iterative-selector}
\end{table}

\begin{table*}[t]
  \centering
  \small
  \input{tables/iterative_regime.tex}
  \caption{\textbf{MuSiQue generation across budgets} ($n{=}128$, Qwen2.5-7B,
  MuSiQue-replay checkpoint; F1). All three selectors fill the budget at token
  level. ``Chain fits'' is the share of questions whose complete gold chain fits
  the evidence budget.}
  \label{tab:iterative-regime}
\end{table*}

\paragraph{The retriever.}
The iterative retriever uses \proofkv's start-span head as its relevance model,
so representation quality is matched. Hop one scores every span against the
question. The best new span is appended to the question (truncated to 64
encoder tokens, at most 256 appended tokens in total), and the expanded query
re-scores all spans, for up to four hops. The retrieved spans are kept in hop
order. There is no candidate graph, no link scoring, no beam, and no
completeness objective. We also evaluated two and four spans per hop and
score-ordered unions; one span per hop for four hops in hop order has the
highest PCR and is the variant we report, with the score-ordered union as a
second reference in generation.

\paragraph{Selection.}
Table~\ref{tab:iterative-selector} places the retriever between independent
ranking and chains at 256 tokens and next to chains at 512 (45.0 vs.\ 46.0).
Both are far above independent ranking with the same head (27.0), which
confirms that what matters is finding the evidence jointly. By depth, chains
lead at three and four hops and the retriever at two.

\paragraph{Generation.}
Table~\ref{tab:iterative-regime} and Figure~\ref{fig:budget-regime} vary the
budget from 64 to 512 tokens on MuSiQue, where gold chains average 372 tokens.
Up to 128 tokens no selector can hold a chain and the three are within three
points of each other. At 192
and 256 tokens chains gain 7.5 and 13.1 F1 over the retriever; against the
score-ordered union the 256-token gain is 8.1 ($[1.0,15.4]$, $p{=}.03$). The
gain is carried by questions whose gold chain does not fit the budget ($+8.8$
at 192, $[3.2,14.9]$; $+14.0$ at 256, $[5.4,22.4]$) and by deep questions
($+23.6$ at 256 for four hops, $[9.0,39.3]$). At 384 and 512 tokens, where 53\%
and 78\% of gold chains fit, the two selectors are within noise of each other,
and both remain more than 11 F1 above independent ranking. The comparison
delimits the claim: composing the chain before spending any byte is most
valuable when the evidence is deep and the budget is tight relative to it.

\subsection{Decomposing the Gap to the Oracle}
\label{app:oracle-gap}

For every question whose gold chain is not retained, we trace the gold chain
through the pipeline and record the first stage at which it is lost
(Table~\ref{tab:oracle-gap}). Every gold span is a candidate by construction,
so candidate-span coverage contributes nothing. The candidate graph misses a
gold link for 2.0\% of questions. The scorer under-scores at least one gold
link for 16.2\% and scores a gold start or end span below the search gate for
10.0\%. The search loses 1.6\% to the beam, and 3.4\% are complete chains that
were found but ranked below the proofs that filled the budget. One question in
500 has a link predicted only in the reverse direction, and none is lost to a
wrong relation label. More than three quarters of the non-budget gap is
therefore scoring (26.2 of 33.4 points), consistent with the flat search ablations of
Appendix~\ref{app:configuration}: the search is not the bottleneck, and a
better scorer converts directly into retained chains.

\subsection{Worked Examples}
\label{app:examples}

\begin{table*}[t]
  \centering
  \small
  \begin{tabular}{@{}p{0.115\textwidth}p{0.855\textwidth}@{}}
  \toprule
  \multicolumn{2}{@{}l}{\textbf{(1) Complete chain, correct answer} \quad (four hops)} \\
  Question & Which county has the location that shares a border with the city that became the state capital of where Representative Thomas Tucker was from? \\
  Gold chain & \emph{Separation of church and state in the U.S.}\ $\rightarrow$ \emph{Charleston, South Carolina} $\rightarrow$ \emph{WWNQ} $\rightarrow$ \emph{Forest Acres, South Carolina} \\
  Scorer & best proof \emph{Thomas Tudor Tucker} $\rightarrow$ \emph{WWNQ} $\rightarrow$ \emph{Forest Acres}: $r{=}0.95$, links 0.84 and 0.97 (coreference), $t{=}0.77$, $P{=}0.55$; third proof through \emph{Charleston}, $P{=}0.41$ \\
  Selection & union of the proofs: all four gold paragraphs and \emph{Thomas Tudor Tucker} (complete) \\
  Answer & ``Richland County'' (gold: Richland County) \\
  \midrule
  \multicolumn{2}{@{}l}{\textbf{(2) Complete chain, decoder error} \quad (three hops)} \\
  Question & What UK label was purchased by the company that, along with the distributor of The Cube, and ABC, is the other major New York-based broadcaster? \\
  Gold chain & \emph{The Cube (film)} $\rightarrow$ \emph{New York City} $\rightarrow$ \emph{Sony Music} \\
  Scorer & best proof equals the gold chain: $r{=}0.66$, links 0.72 and 0.54 (coreference), $t{=}0.27$, $P{=}0.06$ \\
  Selection & the three gold paragraphs plus two further paragraphs (complete) \\
  Answer & ``EMI'' (gold: Oriole Records). The \emph{Sony Music} paragraph names both labels; the decoder picks the wrong one. \\
  \midrule
  \multicolumn{2}{@{}l}{\textbf{(3) Incomplete chain: a gold link is under-scored} \quad (three hops)} \\
  Question & Where do greyhound buses leave from in the city where the performer of Spirit If\ldots\ was formed? \\
  Gold chain & \emph{Spirit If\ldots} $\rightarrow$ \emph{Kevin Drew} $\rightarrow$ \emph{Toronto Coach Terminal} \\
  Scorer & start \emph{Spirit If\ldots} $r{=}0.97$; link \emph{Spirit If\ldots}\,$\rightarrow$\,\emph{Kevin Drew} predicted (coreference); link \emph{Kevin Drew}\,$\rightarrow$\,\emph{Toronto Coach Terminal} proposed by the index but classified \textsc{none} ($0.59$) \\
  Selection & \emph{Spirit If\ldots}, \emph{Toronto Coach Terminal}, and two distractors, without \emph{Kevin Drew} (incomplete) \\
  Answer & ``Philadelphia Greyhound Terminal'' (gold: Toronto Coach Terminal) \\
  \midrule
  \multicolumn{2}{@{}l}{\textbf{(4) Incomplete chain: the candidate graph has no gold link} \quad (two hops)} \\
  Question & As a result of the black death it is estimated that the population of the country for B\^aton \`a feu was reduced by how much? \\
  Gold chain & \emph{B\^aton \`a feu} $\rightarrow$ \emph{Consequences of the Black Death} \\
  Scorer & start \emph{B\^aton \`a feu} $r{=}0.95$; no rule of Table~\ref{tab:candidate-rules} fires for the two gold paragraphs, so the index proposes no link between them; best proof \emph{B\^aton \`a feu} $\rightarrow$ \emph{Black Death}, $P{=}0.54$ \\
  Selection & \emph{B\^aton \`a feu} and two \emph{Black Death} paragraphs (incomplete) \\
  \bottomrule
  \end{tabular}
  \caption{\textbf{End-to-end examples} from the held-out MuSiQue test at 512
  tokens (MuSiQue-replay checkpoint). Italic names are paragraph titles; $r$,
  $t$, and link values are the scorer's start, end, and link probabilities, and
  $P$ is the proof score of Equation~\ref{eq:pathscore}.}
  \label{tab:examples}
\end{table*}

Table~\ref{tab:examples} follows four questions from the question to the
answer. The categories are those of Table~\ref{tab:oracle-gap}. In example~1
the highest-scoring proof is not the annotated chain, yet the union of the
proofs that fit covers every gold paragraph: alternative chains are what the OR
in Equation~\ref{eq:andor} is for. Example~2 separates selection from reading:
the selected chain is exactly the gold chain and the decoder still answers with
the wrong entity from the last paragraph. Examples~3 and~4 are the two ways a
link can be lost before search, in the scorer and in the candidate graph. The
remaining categories are rare enough to state without an example: one question
in 500 has a gold link predicted only in the reverse direction, and none is
lost to a wrong relation label.

\section{Baseline Settings and Audited Comparisons}
\label{app:baseline-contracts}

\subsection{Three Kinds of Baseline}

\emph{Common-interface baselines} run inside the same KVPress-style prompt and
generation harness.\footnote{\url{https://github.com/NVIDIA/kvpress}}
\emph{Official logical baselines} use the authors' selector and report the
resulting logical selection, even when their runner keeps dense tensors
resident. \emph{Physical baselines} execute a smaller tensor or page set and are
eligible for latency and memory claims. Keeping the three apart prevents a
logical selection ratio from being read as measured device memory.

All fixed-token comparisons use the same questions, prompts, decoder, and token
cap. Ratio comparisons receive the same nominal ratio and report the actual
retention after sink and recent-token overlap. Official implementations are
pinned to commits recorded in the release.

\subsection{Common KVPress Matrix}

\begin{table*}[t]
  \centering
  \small
  \input{tables/kvpress_matrix.tex}
  \caption{\textbf{Common-interface ratio matrix} on 128 HotpotQA prompts.
  Actual KV\% verifies physical retention.}
  \label{tab:kvpress-matrix}
\end{table*}

In Table~\ref{tab:kvpress-matrix}, StreamingLLM is strongest at 4\% and 8\%
(27.1 and 32.5 F1), while PyramidKV
reaches 35.2 at 16\%. SnapKV reaches 34.8 and ChunkKV 30.4 at 16\%. All four
physically reduce the retained states in this interface.

\subsection{Official KVzip}

\begin{table}[t]
  \centering
  \small
  \resizebox{\columnwidth}{!}{\input{tables/kvzip_full.tex}}
  \caption{Official KVzip accuracy and materialization at 8k.}
  \label{tab:kvzip-full}
\end{table}

Official KVzip reaches 24.3/31.0/51.5 F1 at fixed 128/256/512 logical tokens
and 39.0/56.3/67.7 at 4/8/16\% (Table~\ref{tab:kvzip-full}). In this evaluation
its retain-cache path materializes the complete dense KV tensor, so the values
are logical accuracy comparisons and are not used for memory or speed claims.
At 16k and 32k on the official 32-example scale suite, Full reaches 48.8 and
39.5 F1; KVzip at 8\% reaches 44.8 and 38.6, and at 16\%, 51.0 and 42.6.

\subsection{Official HeadKV}

\begin{table}[t]
  \centering
  \small
  \resizebox{\columnwidth}{!}{\input{tables/headkv_matrix.tex}}
  \caption{Official HeadKV-R2 on the Mistral-v0.2 HotpotQA prompts. Nominal
  capacity is per attention head; GQA-equivalent tokens and actual KV\% give
  the matched physical cost.}
  \label{tab:headkv}
\end{table}

HeadKV allocates different capacities across attention heads
\citep{fu2025headkv}; Table~\ref{tab:headkv} gives its results. Under grouped-query attention \citep{ainslie2023gqa}, 32
nominal tokens per head correspond to about 128 uniform tokens and 7.3\% actual
KV; the run reaches 34.9 F1. A nominal cap of 128 corresponds to 512
GQA-equivalent tokens and 29.1\% KV, which is why nominal per-head capacities
are not mixed with the exact uniform-token table in the main paper.

\subsection{Official CompressKV and Similarity Graphs}

\begin{table}[t]
  \centering
  \small
  \resizebox{\columnwidth}{!}{\input{tables/baseline_matrix.tex}}
  \caption{\textbf{HotpotQA at exact retained-token budgets} ($n{=}128$,
  Qwen2.5-7B). All methods receive the same prompts and decoder. The body
  reports every method run at both 128 and 256 tokens; the final line reports
  every method run at 512. CompressKV uses its official repository;
  H$_2$O-style is separately instrumented.}
  \label{tab:fixed}
\end{table}

The official CompressKV repository is evaluated at exact 128/256/512 prompt
tokens and reaches 61.5/64.9/64.0 F1 (Table~\ref{tab:fixed}). At 128 tokens it is level with \proofkv
chains ($p{=}.990$). At 256 and 512, \proofkv's best selection leads by 9.6 and
10.6 F1. GraphKV is represented by the similarity-propagation reference of
Appendix~\ref{app:topology}; no value is attributed to its official
implementation.

\subsection{Paired Endpoints on the Five-Task Suite}

\begin{table*}[t]
  \centering
  \small
  \input{tables/contract_endpoints.tex}
  \caption{\textbf{Precommitted paired endpoints.} The two Root rows use
  Holm-adjusted two-sided sign-flip $p$ values; the LLMLingua-2 row is the
  single identical-token endpoint. Inference clusters by model, task, and
  capacity with 50k bootstrap and sign-flip replicates.}
  \label{tab:contract-endpoints}
\end{table*}

Root and \proofkv use one scorer, one prompt, one decoder, and one capacity
cap; Root ranks start spans independently and uses no links. The LLMLingua-2
comparison is stricter: both methods retain exactly 128, 256, or 512
decoder-tokenized positions on every example, so their mean and maximum token
differences are zero. The unseen-task endpoint contains Qasper and
MultiFieldQA only. Neither appears in scorer training, and no dataset-specific
parser enters selection.

\begin{table}[t]
  \centering
  \small
  \resizebox{\columnwidth}{!}{\input{tables/v10_external.tex}}
  \caption{\textbf{Task-adapted RULER stress test.} Exact match is
  equal-weighted across two models, two tasks, and four capacities. The
  compiler uses a deterministic adapter for RULER's variable-assignment
  format; this is not zero-shot scorer transfer.}
  \label{tab:v10-external}
\end{table}

For RULER \citep{hsieh2024ruler} (Table~\ref{tab:v10-external}), an adapter
recovers explicit
variable-assignment links from the visible text and compiles them through the
same budget and physical interfaces. The resulting 90.7 versus 50.9 exact match
shows that the architecture can host a task-adapted chain compiler; transfer of
the learned scorer without any parser is established by the Qasper and
MultiFieldQA endpoint above.

\subsection{Selector Substitution with Official Code}
\label{app:official-boundary}

\begin{table}[t]
  \centering
  \small
  \resizebox{\columnwidth}{!}{\input{tables/v10_official_boundary.tex}}
  \caption{\textbf{Selector substitution.} \proofkv's chain selection is
  replaced by a generic direct selector and compared with official CompressKV
  and HeadKV code over two models and four capacities.}
  \label{tab:official-boundary}
\end{table}

When \proofkv's chain selection is replaced by a generic direct selector
(Table~\ref{tab:official-boundary}), the
result is 20.1 F1 against 29.0 for the official eviction implementations.
Graph selection without composed chains does not match specialized eviction
code: the gains reported in this paper come from composing chains, routing,
and compiling them together.

\section{Natural Long-Context Packing}
\label{app:packing}

\begin{figure*}[t]
  \centering
  \includegraphics[width=\textwidth]{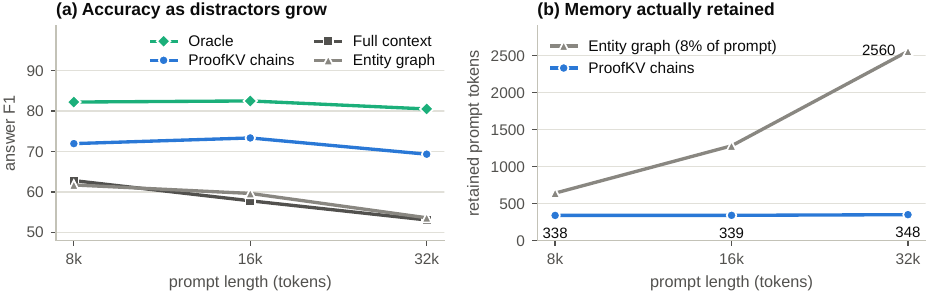}
  \caption{\textbf{The selected chain stays the same size while distractors
  grow.} (a)~Full context and the entity graph lose accuracy as documents are
  added; \proofkv stays above 69 F1. (b)~The chain selection stays near 340
  tokens while the entity graph follows its 8\% budget.}
  \label{fig:packed-scaling}
\end{figure*}

\subsection{Scale Results}

At 8k, 16k, and 32k, the chain selection retains about 338, 339, and 348
tokens (Figure~\ref{fig:packed-scaling}), which explains the falling ratios (4.2/2.1/1.1\%) in
Table~\ref{tab:packed}. The entity graph follows the nominal 8\% budget and
grows from roughly 640 to 2,560 tokens. With that extra memory it reaches
61.7/59.6/53.6 F1. The difference is not capacity; it is what the retained
memory represents.

\subsection{Related Distractors}

The packed prompts above add documents that are unrelated to the question. To
test selection among confusable material, we rebuilt the same 128 prompts with
two other pools: the pages with the highest TF-IDF similarity to the question,
as in HotpotQA's own distractor construction, and pages that mention the
question's entities (both decoded on the A100). Pages that contain the answer
are excluded, and the packing audit of Table~\ref{tab:packed-protocol} passes
on all 768 new prompts.
The added pages are 13--50 times more similar to the question than the
unrelated ones. Table~\ref{tab:packed} shows that the advantage over Full
holds: $+12.3$, $+11.2$, and $+19.3$ F1 with TF-IDF distractors and $+4.5$,
$+10.9$, and $+15.0$ with same-entity distractors at 8k, 16k, and 32k. The
selected chain stays at 1.0--4.2\% of the prompt. With related material,
\proofkv stays ahead of Full and the entity graph at every length.

\subsection{Complete-Support Stratification}

\begin{table}[t]
  \centering
  \small
  \resizebox{\columnwidth}{!}{\input{tables/support_coverage.tex}}
  \caption{\textbf{HotpotQA answer F1 by completeness of annotated support.} A
  selection is complete when gold-token recall is 1.0; rows use exact-budget
  \proofkv chains.}
  \label{tab:support-coverage}
\end{table}

At 128/256/512 tokens, 23/82/91 of 128 selections contain every annotated support token
(Table~\ref{tab:support-coverage}). Complete selections reach 79.7/80.9/78.8 F1 and incomplete ones
57.3/51.9/64.1; the gap is positive at every budget. This stratification is
descriptive, because completeness is not randomized; the equal-byte
interventions provide the controlled test. The 512-token ceiling of 78.8 for
complete selections separates decoder error from selection error, which is why
the paper reports both PCR and downstream F1.

\subsection{Packing-Seed Replication}

\begin{table}[t]
  \centering
  \small
  \resizebox{\columnwidth}{!}{\input{tables/packing_seeds.tex}}
  \caption{Independent 8k packing seeds, 128 questions per seed.}
  \label{tab:packing-seeds}
\end{table}

Across seeds 911, 1907, and 2718, \proofkv gains 9.2, 9.9, and 18.6 F1 over Full
(Table~\ref{tab:packing-seeds}). The question-clustered mean is $+12.55$ with 95\% CI $[6.60,18.53]$ and
$p{=}6.5{\times}10^{-5}$. Against the entity graph, the clustered gain is
$+10.69$ ($[5.58,15.93]$, $p{=}7.0{\times}10^{-5}$). The chain-union and AND/OR
predictions agree on 99.2--100\% of questions.

\subsection{Prompt Construction Audit}

\begin{table}[t]
  \centering
  \small
  \resizebox{\columnwidth}{!}{\input{tables/packed_protocol.tex}}
  \caption{Independent packing-protocol audit. Utilization is actual prompt
  length divided by its target.}
  \label{tab:packed-protocol}
\end{table}

The audit reconstructs 192 prompts across three target lengths. Every prompt
passes the answer-leak, duplicate-page, question-identity, and tokenizer checks.
Median utilization is 99.56\%, 99.81\%, and 99.89\% at 8k, 16k, and 32k.

\subsection{Budget Saturation}

Doubling the nominal cap from 8\% to 16\% changes none of the 384 chain-union
predictions across 8k, 16k, and 32k. Mean retention changes from 4.227\% to
4.235\% at 8k and is unchanged at the longer lengths. The 16\% selection still
beats Full by 13.66 F1 in the question-clustered length analysis (95\% CI
$[7.97,19.34]$): the compiler stops at complete proofs instead of filling
unused nominal capacity.

\section{Decoder Transfer}
\label{app:decoder-transfer}

Tables~\ref{tab:matrix-mistral02}--\ref{tab:matrix-qwen3} repeat the HotpotQA
budget matrix with Mistral-7B-Instruct-v0.2, Mistral-7B-Instruct-v0.3, and
Qwen3-8B, with the scorer and the selection policy unchanged.

\begin{table*}[t]
  \centering
  \small
  \input{tables/matrix_mistral02.tex}
  \caption{HotpotQA matrix with Mistral-7B-Instruct-v0.2. Fixed-token rows
  contain five compact selectors; ratio rows add Full as the sixth.}
  \label{tab:matrix-mistral02}
\end{table*}

\begin{table*}[t]
  \centering
  \small
  \input{tables/matrix_mistral03.tex}
  \caption{HotpotQA matrix with Mistral-7B-Instruct-v0.3. Fixed-token rows
  contain five compact selectors; ratio rows add Full as the sixth.}
  \label{tab:matrix-mistral03}
\end{table*}

\begin{table*}[t]
  \centering
  \small
  \input{tables/matrix_qwen3.tex}
  \caption{HotpotQA matrix with Qwen3-8B \citep{yang2025qwen3}. Fixed-token
  rows contain five compact selectors; ratio rows add Full as the sixth.}
  \label{tab:matrix-qwen3}
\end{table*}

\begin{table}[t]
  \centering
  \small
  \resizebox{\columnwidth}{!}{\input{tables/qwen14b_scale_transfer.tex}}
  \caption{\textbf{Precommitted 14B transfer.} QA-F1 is macro-averaged over 46
  held-out examples per task. Compact columns are total-token caps; LL-2
  (LLMLingua-2) matches \proofkv's retained tokens exactly. Bold marks the best
  compact method.}
  \label{tab:qwen14b-scale}
\end{table}

\paragraph{Qwen2.5-14B.} Before observing predictions, we fixed Qwen2.5-14B-Instruct revision
\texttt{cf98f3b3}, indices 1--46, the 128/256/512 caps, and the scorer. Its
tokenizer reproduces every Qwen2.5-7B prompt count in the manifest. No scorer
training, task parser, or threshold is changed for 14B.

Across 690 paired observations, \proofkv exceeds Root by 15.55 F1 (95\% CI
$[13.00,18.14]$) and LLMLingua-2 at identical tokens by 20.86
($[18.30,23.49]$); both Holm-adjusted $p$ values are $1.83{\times}10^{-4}$. The
mean and maximum token differences to LLMLingua-2 are zero, and all 2,070
compact rows satisfy their caps.

\paragraph{7B--8B decoders.} Across Qwen2.5, Mistral-v0.3, and Qwen3, chains improve over the entity graph
in all nine fixed-budget cells. On Mistral-v0.3, the 128- and 512-token gains
are $+7.98$ (95\% CI $[1.24,14.66]$) and $+10.22$ ($[3.49,17.02]$). On Qwen3,
the 128- and 256-token gains are $+11.24$ ($[3.06,19.43]$) and $+12.05$
($[4.33,19.86]$). Mistral-v0.2 supplies a further architecture check and the
exact-prompt bridge to HeadKV.

The selections are text positions fixed before the decoder runs. Transfer
therefore tests whether the chosen spans express model-independent evidence,
not whether the selector has reconstructed one decoder's attention map; the
consistent direction across four decoder versions supports the former.

\section{Compiler Fidelity}
\label{app:compiler}

\begin{figure*}[t]
  \centering
  \includegraphics[width=\textwidth]{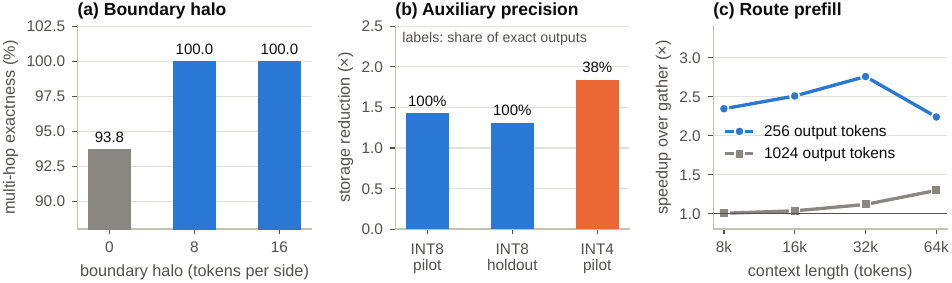}
  \caption{\textbf{Compiler diagnostics.} (a)~A boundary halo of eight tokens
  restores multi-hop exactness on the fidelity probe. (b)~INT8 auxiliary states
  reproduce every output on the pilot and the holdout; INT4 does not.
  (c)~Route prefill improves total latency over gather as context grows.}
  \label{fig:compiler-diagnostics}
\end{figure*}

\subsection{Contextualization and Boundary Halo}

\begin{table*}[t]
  \centering
  \small
  \input{tables/context_halos.tex}
  \caption{Selective-prefill fidelity probe ($n{=}32$ per task). KV\% includes
  the halo.}
  \label{tab:context-halos}
\end{table*}

Compact prefill preserves original position IDs but removes the neighboring
tokens that contextualized a span boundary in the full prompt. A probe with
known answers measures the effect (Figure~\ref{fig:compiler-diagnostics}a,
Table~\ref{tab:context-halos}). Exact retrieval is insensitive: all three
halo sizes reach 100\% accuracy and top-token agreement. Multi-hop composition
is stricter: with no halo, exactness is 93.8\%; eight tokens on each side
restore 100\% at 9.47\% retention, and sixteen keep 100\% at 10.27\%.
First-token KL decreases monotonically from 0.0092 to 0.0059. The compiler
therefore offers the halo as an option. The accuracy experiments of this paper
run without it ($h{=}0$), so their budgets contain no halo tokens.

Layer traces show that value vectors diverge more than keys after selective
prefill, especially in deeper layers, which is consistent with missing local
contextualization and not with an incorrect absolute position.

\subsection{Tiered Precision}

\begin{table*}[t]
  \centering
  \small
  \input{tables/precision.tex}
  \caption{Precision of the auxiliary tier. The chain selection stays in BF16
  in every row.}
  \label{tab:precision}
\end{table*}

INT8 gives 1.43$\times$ additional storage reduction in the pilot with 8/8 exact generations
(Table~\ref{tab:precision}). The independent 64-example holdout gives 1.31$\times$, 64/64
exact generations, and exactly zero F1 change. INT4 reaches 1.84$\times$ but
reproduces 3/8 generations. The system therefore offers an INT8 auxiliary tier
and keeps the selected chains in BF16, in line with KV quantization results
\citep{liu2024kivi,hooper2024kvquant}.

\subsection{One Selection, Two Physical Backends}

The compact-prefill backend gathers selected embeddings, restores their
original positions, runs prefill over those positions, and materializes the
resulting KV tensor. The paged backend converts the same sorted positions to
16-token page requests \citep{kwon2023pagedattention}. Selection hashes are
checked before timing. Quality comparisons use compact prefill because they
need exact selected-token semantics; serving measurements use paged execution
because it avoids contiguous tensor reconstruction.

\section{Serving and Physical Memory}
\label{app:systems}

\begin{figure}[t]
  \centering
  \includegraphics[width=\columnwidth]{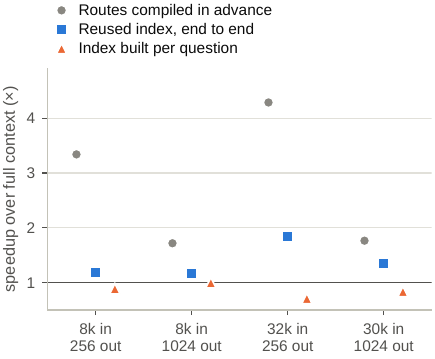}
  \caption{\textbf{H100 serving speedup over full context} (paired means over
  80 batches; 95\% intervals are narrower than the markers). Selections
  compiled in advance give the backend ceiling; the reused-index series
  includes query scoring and chain selection.}
  \label{fig:serving}
\end{figure}

Table~\ref{tab:v10-efficiency} gives the physical accounting on the five-task
suite, and Figure~\ref{fig:serving} the end-to-end serving speedups analyzed
below.

\begin{table}[t]
  \centering
  \small
  \resizebox{\columnwidth}{!}{\input{tables/v10_efficiency.tex}}
  \caption{\textbf{Physical accounting on the five-task suite.} Comparisons are
  paired on model, task, example, and total-KV budget. KV bytes are measured
  from the materialized cache; time is the matched offline path.}
  \label{tab:v10-efficiency}
\end{table}

\subsection{Selector-Inclusive Serving}

\begin{table}[t]
  \centering
  \small
  \resizebox{\columnwidth}{!}{\input{tables/serving_table.tex}}
  \caption{Mean paired H100 speedup over Full. ``Reusable E2E'' includes query
  scoring and chain selection with a shared document index; ``Cold E2E''
  rebuilds the index for the question.}
  \label{tab:appendix-serving}
\end{table}

With a shared index the 95\% intervals are $[1.155,1.195]$ at 8k/256,
$[1.152,1.164]$ at 8k/1024, $[1.818,1.865]$ at 32k/256, and $[1.336,1.355]$ at
30k/1024. The audit verifies 80 complete paired batches per mode, identical
selection hashes, finite timings, and no output corruption.

\begin{table}[t]
  \centering
  \small
  \resizebox{\columnwidth}{!}{\input{tables/reuse_q.tex}}
  \caption{\textbf{Questions per document and break-even.} Speedup over Full
  from measured components. At $Q{=}1$ the component latency equals the
  measured cold total; its ratio of aggregated latencies can differ by 0.01
  from Table~\ref{tab:appendix-serving}, which reports the mean paired
  batch-level ratio.}
  \label{tab:reuse-q}
\end{table}

\paragraph{Which workloads reuse an index.}
The index is an investment per document. The analysis in
Table~\ref{tab:reuse-q} uses no fitted model: for each regime,
$T_{\textsc{ProofKV}}(Q)=T_{\text{index}}+Q\,T_{\text{shared}}$ and
$T_{\text{Full}}(Q)=Q\,T_{\text{Full}}$, with the three components measured
independently. All four regimes break even at the second question, and at
$Q{=}8$ the speedup is 1.14--1.54$\times$. The intended deployments are those
in which a document outlives a question: question answering over a report or a
contract, multi-turn assistants over a fixed context, and batch analytics that
ask many questions of each document. For a document that is queried once, the
cold column of Table~\ref{tab:appendix-serving} applies.
Appendix~\ref{app:reuse-risk} measures reuse up to sixteen questions.

\subsection{Paged-vLLM Backend}

\begin{table}[t]
  \centering
  \small
  \resizebox{\columnwidth}{!}{\input{tables/vllm_backend.tex}}
  \caption{vLLM paged backend with selections compiled in advance (selection
  time excluded).}
  \label{tab:vllm-backend}
\end{table}

With selections compiled in advance (Table~\ref{tab:vllm-backend}), the
backend reaches 3.386$\times$
throughput at 256 output tokens and 1.728$\times$ at 1024, with 15.29$\times$
and 6.89$\times$ less active paged KV. On its 32-question accuracy suite, the
paged selection reaches 68.33 F1 against 43.76 for Full ($+24.57$, 95\% CI
$[10.52,39.57]$) and exactly matches the compact-prefill generations. The audit
covers 736 request records and 43 batch records.

\subsection{Batch-Aware Route Prefill}

\begin{table*}[t]
  \centering
  \small
  \input{tables/route_frontier.tex}
  \caption{Batch-aware route prefill against production gather. The four
  output-256 cells use the largest batch that fits each context; output-1024
  uses batch one.}
  \label{tab:route-frontier}
\end{table*}

At 256 output tokens (Table~\ref{tab:route-frontier}), route prefill is
12.41--18.95$\times$ faster than
production gather in the prefill phase, and total latency improves
2.24--2.75$\times$. Decode throughput ratios stay within 0.99--1.00, while peak
memory falls to 63--80\% of gather. At 1024 output tokens, total speedup grows
from 1.004$\times$ at 8k to 1.297$\times$ at 64k. An in-place gather reproduces
the same ordering (2.350/2.509/2.750/2.240$\times$ at 256 output tokens and
1.015/1.044/1.129/1.298$\times$ at 1024), so the advantage is not an artifact
of copying the baseline cache. This matrix describes the backend and is not
part of the selector-inclusive claim.

\section{Reuse and Confidence Gating}
\label{app:reuse-risk}

\begin{figure*}[t]
  \centering
  \includegraphics[width=\textwidth]{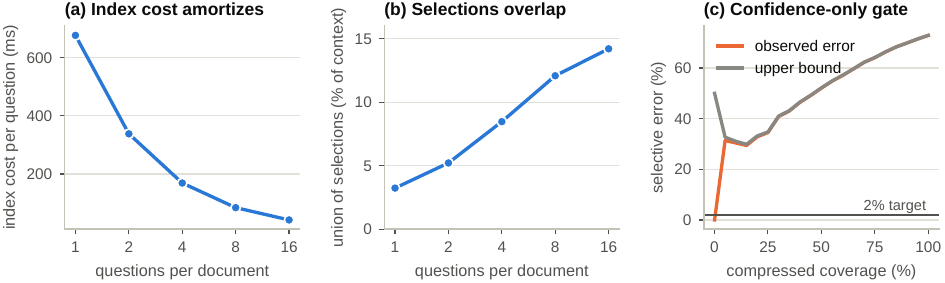}
  \caption{\textbf{Index reuse and the confidence-only gate.} (a)~The index
  cost per question falls as more questions share a document. (b)~The union of
  the selections of all questions grows sublinearly. (c)~Selective error of a
  confidence-only gate as coverage grows, against the 2\% target.}
  \label{fig:reuse-risk}
\end{figure*}

\subsection{Multi-Query Reuse}

\begin{table*}[t]
  \centering
  \small
  \input{tables/multiquery.tex}
  \caption{One 11k document with 1--16 questions: index amortization and growth
  of the union of selections.}
  \label{tab:multiquery}
\end{table*}

The index takes 675.8\,ms to build once (Figure~\ref{fig:reuse-risk}a).
Amortized cost falls to
337.9/169.0/84.5/42.2\,ms for 2/4/8/16 questions. The union of selections grows
from 3.24\% of the context for one question to 14.22\% for sixteen, while the
tokens added per question fall from 358 to 98. Pairwise Jaccard overlap stays
at 28.6--35.1\%: questions share document evidence without sharing one
selection.

\subsection{Confidence-Only Gating}

We evaluated whether proof scores can support a guarantee stronger than
routing: a gate that answers from compact memory only when the scores are high
and otherwise falls back to full context. With a target of at most 2\%
selective error and at least 80\% coverage at a fixed 8\% budget, no threshold
on the calibration split satisfies both, so the gate falls back on every test
question. An adaptive 4/8/16\% variant accepts 34 of 1,017 test questions
(3.34\% coverage) at 14.7\% selective error and retains 97.2\% of the KV on
average. Proof scores rank selections well but are not calibrated failure
probabilities, which is why \proofkv exposes them for ranking and routing and
makes no safety or coverage guarantee. The margin router of
Section~\ref{sec:routing} is a different mechanism: it always chooses between
two compact selectors, using a threshold on the top-two margin.

\section{Margin Routing: Held-Out Evaluation}
\label{app:evidencepack}

\begin{figure*}[t]
  \centering
  \includegraphics[width=\textwidth]{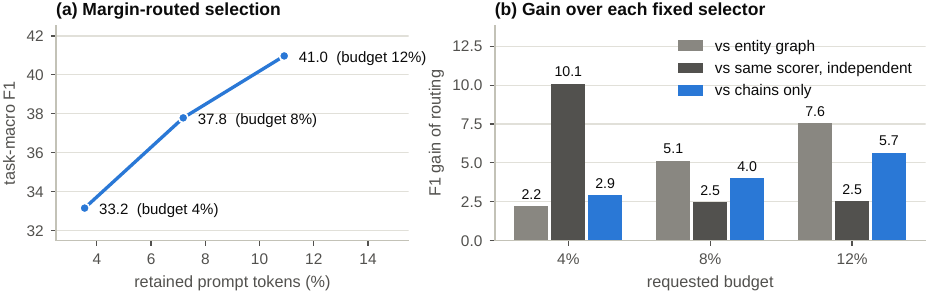}
  \caption{\textbf{Margin routing on the second held-out interval} (MuSiQue and
  2WikiMultiHopQA at 8k, Qwen2.5-7B, $n{=}64$ per task). (a)~Task-macro F1
  against the share of the prompt actually retained. (b)~F1 gain of the router
  over each fixed compact selector at every requested budget.}
  \label{fig:evidencepack}
\end{figure*}

\begin{table}[t]
  \centering
  \small
  \resizebox{\columnwidth}{!}{\input{tables/v22_risk_length.tex}}
  \caption{\textbf{Margin router across context lengths.} Task macros over
  MuSiQue and 2WikiMultiHopQA ($n{=}128$ per task and length); requested
  retention is 8\%.}
  \label{tab:v22-risk-length}
\end{table}

The first evaluation contains 768 matched question--length pairs
(Table~\ref{tab:v22-risk-length}). The router
uses the chain selector when the top-two proof-score margin exceeds 0.17 and the
entity-graph selector otherwise; no task label or decoder output is available
to it. Both branches are taken at least 23 times in every task--length cell.
Aggregate paired gains are $+2.27$ over the entity graph, $+4.97$ over Root,
$+3.50$ over always using chains, and $+3.15$ over Full, with all 95\% intervals
above zero after Holm correction. The conclusion is at the task-macro level;
among the six task--length cells, MuSiQue at 8k is the one in which Full is
ahead (by 3.19).

\begin{table}[t]
  \centering
  \small
  \resizebox{\columnwidth}{!}{\input{tables/v25_budget_pareto.tex}}
  \caption{\textbf{Budget sweep on the second interval} at 8k ($n{=}64$ per
  task). Retained is measured after overlap and deduplication; deltas are
  task-macro F1 points.}
  \label{tab:v25-budget}
\end{table}

On the second interval (Figure~\ref{fig:evidencepack},
Table~\ref{tab:v25-budget}), all nine comparisons
with the three fixed compact selectors are positive. Across the three
registered budgets, the curve-level gain over the entity graph is $+4.97$ F1
(95\% CI $[1.74,8.65]$, Holm $p{=}.0178$); the individual budget points
describe the measured quality--memory frontier against Root, chains only, and
Full.

\section{Design Decisions Settled on Held-Out Gates}
\label{app:negative-branches}

\begin{table*}[t]
  \centering
  \small
  \resizebox{\textwidth}{!}{\input{tables/failure_gates.tex}}
  \caption{\textbf{Candidate components and their held-out gates.} A component
  enters the architecture only if it passes a gate fixed in advance; the four
  listed here are not part of \proofkv.}
  \label{tab:failure-gates}
\end{table*}

Each component of \proofkv was admitted through a gate fixed before its
held-out data were read. Table~\ref{tab:failure-gates} lists the candidates
that were evaluated and left out, which documents why the final system is as
simple as it is.

\paragraph{Auxiliary-cap fill.}
Filling leftover bytes with individually relevant spans is positive on the 8k
development split. On a disjoint holdout at 8k and 16k it changes F1 by $-1.22$
and $-0.18$ (question-clustered mean $-0.70$, 95\% CI $[-5.41,4.02]$). The
packed-context results therefore use complete chains only.

\paragraph{Layer-specific residual.}
Letting each layer keep its own extra tokens equals a shared selection of the
same size (both 44.61 F1 on the development pilot), while removing the shared
chain selection loses 13.99 F1. The compiler therefore keeps one selection
across all layers.

\paragraph{Confidence-only gate.}
See Appendix~\ref{app:reuse-risk}.

\paragraph{Scope check on LongBench v2.}
\begin{table}[b]
  \centering
  \small
  \resizebox{\columnwidth}{!}{\input{tables/longbench.tex}}
  \caption{LongBench v2 scope check ($n{=}128$). Accuracy is the
  task-normalized binary score used by the runner.}
  \label{tab:longbench}
\end{table}
LongBench v2 \citep{bai-etal-2025-longbench} mixes summarization,
classification, code, and QA, and 97 of the 128 sampled inputs exceed the 32k
model window. Full reaches 36.72, the entity graph 30.47 at 8\% of the KV, and
\proofkv 31.25 at 1.15\% (Table~\ref{tab:longbench}): with one eighty-seventh of
the memory, chain selection keeps 85\% of Full's accuracy on tasks it was not
designed for. The claims of this paper are stated for structured-evidence QA,
where an evidence chain is defined.

\paragraph{Halo on Qwen3.}
Adding 8- or 16-token halos to Qwen3 selections leaves its development matrix
essentially unchanged. A halo repairs boundary contextualization; it does not
add evidence that the selector did not choose, so the two are separate knobs
and the reported runs keep $h{=}0$.

\section{Integrity Audits}
\label{app:integrity}

\paragraph{Zero-F1 audit.}
The audit recomputes every per-example F1 from normalized prediction and
reference strings. On the MuSiQue intervention run it finds 452 zero-F1 rows;
all contain non-empty predictions and references, and none changes under
independent recomputation. It also verifies 768 unique example--method keys
against 768 expected keys. The zeros are genuine wrong answers, not missing
generations, join failures, or metric underflow.

\paragraph{Selection and systems integrity.}
Selector-inclusive serving contains 80 paired batches for every mode and
regime. Selection hashes match across the three modes; every timing is finite
and positive, batch sizes agree, and generated outputs are present. The
paged-vLLM audit separately verifies 736 request rows, 43 batch rows, zero
corrupted requests, and exact generation agreement between the two compilers
on its accuracy suite.

\paragraph{Result inventory.}
The evidence builder scans 1,377 JSON result files and hashes them (781 unique
payloads; the rest are verified copies). Tables and figures are regenerated
from one canonical result file and from the follow-up summary; no number in the
paper is copied by hand from a log.

\section{Statistical Ledger}
\label{app:statistics-ledger}

\begin{table*}[t]
  \centering
  \small
  \input{tables/statistical_ledger.tex}
  \caption{\textbf{Paired comparisons of the original evaluation.} Deltas and
  intervals are percentage points. Selector and downstream rows use two-sided
  paired randomization; the MuSiQue interventions use the one-sided direction
  fixed in advance, because each intervention removes structure. Follow-up
  comparisons are in Appendix~\ref{app:followup}.}
  \label{tab:statistical-ledger}
\end{table*}

Table~\ref{tab:statistical-ledger} collects the paired comparisons of the
original evaluation. The two selector comparisons use 500 paired questions.
The fixed-token HotpotQA rows show \proofkv level with CompressKV at 128 tokens
and ahead at 256 and 512: its advantage appears once the budget can hold a
multi-span proof. The three-seed packed comparison is clustered by the 128
underlying questions, because the same answer and supports recur across seeds.

\begin{table}[t]
  \centering
  \small
  \resizebox{\columnwidth}{!}{\input{tables/crossmodel_statistics.tex}}
  \caption{Paired chains-minus-entity-graph differences across decoders
  (F1 points).}
  \label{tab:crossmodel-statistics}
\end{table}

Table~\ref{tab:crossmodel-statistics} gives the paired cross-decoder
comparisons. Every cell improves, and four of the six intervals are strictly
positive: Mistral-v0.3 at 128 and 512, and Qwen3 at 128 and 256.

Bootstrap intervals use percentile endpoints because the paired F1 difference
is bounded, asymmetric, and has point mass at zero. Randomization tests flip
paired signs under the sharp null. Serving intervals resample paired batches.
Exact-zero INT8 differences are reported as $[0,0]$ only after verifying exact
generation identity for every holdout example.

\section{Evaluation Coverage}
\label{app:evaluation-coverage}

\begin{table*}[t]
  \centering
  \small
  \input{tables/evaluation_inventory.tex}
  \caption{\textbf{Evaluation inventory.} ``Conditions'' counts the principal
  budget, decoder, selection, or systems variants.}
  \label{tab:evaluation-inventory}
\end{table*}

The evaluation is redundant along distinct axes on purpose
(Table~\ref{tab:evaluation-inventory}). The 500-question
held-out selector test isolates chain retention. Three downstream datasets test
whether retention produces usable decoder inputs. Four decoder versions test
whether a selection is tied to one attention implementation. Three context
lengths, three packing seeds, and two related-distractor pools test scale,
ordering, and confusability. Equal-byte interventions on three datasets test
the mechanism. Compact prefill, route prefill, and paged vLLM test whether one
selection can be realized physically.

These blocks are not interchangeable. A high PCR alone would not show that the
decoder can use selectively contextualized states; downstream F1 supplies that
link. A downstream gain alone could be generic denoising; removing one link at
equal bytes isolates the chain. A low retained ratio alone would not imply
device savings; resident bytes and active pages supply the physical
measurement. A backend speedup alone could disappear after selection; the
selector-inclusive shared-index experiment closes that last gap.

\section{Configuration and Search Stability}
\label{app:configuration}

\begin{table}[t]
  \centering
  \small
  \input{tables/policy_hyperparameters.tex}
  \caption{Selector and compiler configuration used for all held-out and
  downstream results.}
  \label{tab:policy-hyperparameters}
\end{table}

Table~\ref{tab:policy-hyperparameters} specifies every parameter that changes
a selection. The candidate set bounds link scoring; the start-span and chain
beams bound search; the proof-set and subset beams bound AND/OR selection.
Sink, recent, halo, and page values determine the physical translation.

\begin{table}[t]
  \centering
  \small
  \setlength{\tabcolsep}{2.5pt}
  \resizebox{\columnwidth}{!}{\input{tables/training_negatives.tex}}
  \caption{Link-level training balance in the mixed-replay and final
  HotpotQA-focused stages.}
  \label{tab:training-negatives}
\end{table}

\begingroup\widowpenalty=10000 The negative distribution is intentionally much larger than the positive link
set (Table~\ref{tab:training-negatives}). In mixed replay, wrong-middle and
wrong-source items outnumber positives by 4.67$\times$ and 2.81$\times$. The
final stage preserves those hard cases while increasing the share of
positives.\par\endgroup

\paragraph{Search ablations.}
Four 128-example development runs vary frontier expansion, maximum chain
length, and score normalization. At 256 tokens, the default search reaches
51.56 PCR; the expanded frontier reaches 50.00, the longer chain cap 51.56, and
normalized scores 51.56. Across 8\% and 256-token budgets, no variant moves PCR
by more than 1.56 points: the bounded search sits on a flat local frontier and
is its least expensive member. An alternative anytime objective swept at
weights 0.10, 0.25, and 0.50 reaches 73.83 PCR without auxiliary filling and
76.17--76.56 with it, against 73.83/76.56 for the direct objective of
Equation~\ref{eq:andor}, so the direct objective is kept. Together with
Appendix~\ref{app:oracle-gap}, this locates the remaining headroom in the
scorer, not in a more elaborate search.

\section{Implementation Notes}
\label{app:implementation}

\paragraph{Evidence Index.}
For a document with $N$ spans, the index stores $O(N)$ span records and the
candidate links of Table~\ref{tab:candidate-rules}. The link scorer is never
applied to all $N^2$ pairs: question-conditioned start and end scores reduce
the active set to $C{=}32$ spans, and link scoring is bounded by $C(C-1)$
pairs.

\paragraph{Proof search.}
For each start span, beam search maintains the current end span, the ordered
span set, the link sequence, and the accumulated score. Expansion rejects
repeated spans and chains beyond eight links. A chain is admitted as a proof
when it has at least two spans and its end-span probability passes the floor.
Equivalent span sets are deduplicated by keeping the highest-scoring
derivation, and at most eight proofs are returned, which is what lets the
selector search unions of proofs directly instead of relaxing the objective to
additive span scores.

\paragraph{AND/OR selection.}
Selector states contain a proof subset, the union of its spans, total bytes,
and the objective of Equation~\ref{eq:andor}. At each step the selector adds
one unused proof, recomputes the deduplicated byte cost, and keeps the 128 best
feasible states. Ties prefer fewer bytes, then fewer spans. The chain-union
variant instead takes proofs in score order; the auxiliary variant fills
remaining capacity with start-ranked spans.

\paragraph{Physical selection.}
The physical selection is the sorted union of proof spans, optional boundary
halos, four sink positions, and the recent tail. All positions are unique and
inside the original prompt. Compact prefill gathers input embeddings and
supplies original absolute positions. Paged execution maps each position to a
page and offset and deduplicates pages. The serialized selection includes
prompt, tokenizer, and policy fingerprints, the selected positions, and the
page map; this serialization is what the systems comparisons hash.

\section{Extended Related Work}
\label{app:extended-related}

\paragraph{Attention and long-context memory.}
Transformers turn prior tokens into reusable key and value states
\citep{vaswani2017attention}. Grouped-query attention reduces the number of KV
heads \citep{ainslie2023gqa}, and FlashAttention-2 improves the efficiency of
attention without changing which states remain available
\citep{dao2024flashattention2}. InfLLM and LM-Infinite extend usable context
with specialized memory or attention masks
\citep{xiao2024infllm,han2024lminfinite}. \proofkv addresses an orthogonal
question: once a model and an attention kernel are chosen, which evidence
should be materialized at all.

\paragraph{Retrieval.}
Retrieval-augmented generation and dense passage retrieval move relevant text
into the prompt before generation \citep{lewis2020rag,karpukhin2020dpr}.
\proofkv starts after the long document is already in hand and decides which of
its positions become KV; the multi-hop retrievers discussed in the main text
are its closest relatives in spirit.

\paragraph{Quantization and serving.}
KIVI and KVQuant quantize cached states \citep{liu2024kivi,hooper2024kvquant}
and compose with selection: \proofkv keeps selected chains in BF16 and allows
INT8 only for auxiliary states. MosaicKV compresses the sequence and channel
dimensions jointly \citep{qiang2026mosaickv}. PagedAttention shows how physical
layout and paging shape serving throughput \citep{kwon2023pagedattention};
\proofkv's paged path reduces the active historical memory read by each decode
step and reports selector-inclusive performance separately from the backend
ceiling.

\paragraph{Evaluation.}
BABILong and RULER probe long-range tracking with generated tasks
\citep{kuratov2024babilong,hsieh2024ruler}, and Lost-in-the-Middle shows that
making evidence available is not the same as using it reliably
\citep{liu2024lost}. Compression can also damage instructions
\citep{chen-etal-2026-pitfalls}, which is one reason we report each setting
separately. Our use of PCR, downstream F1, equal-byte interventions, and
physical serving tests each link from selection to answer.

\makeatletter\global\@fptop=0pt\relax\makeatother
\section{Released Artifacts}
\label{app:artifacts}

The repository linked on the first page contains the \proofkv package, the
experiment and analysis scripts, and the result records behind every table and
figure, with per-example predictions and scores for the generation
experiments. Its release page provides the final scorer checkpoint, which
reproduces every result attributed to it in Table~\ref{tab:checkpoints}, and
the MuSiQue-replay checkpoint used for the held-out selector test. Both
checkpoints are also on Hugging Face at
\url{https://huggingface.co/XingjianZhangDev/ProofKV-scorer}, and the result
records at \url{https://huggingface.co/datasets/XingjianZhangDev/ProofKV}. Raw
benchmark corpora and decoder weights are referenced by their public
identifiers and revisions. The repository documents the commands that
recompute every follow-up statistic, regenerate the tables and figures from
the released records, and re-run the held-out selector test from the released
checkpoint.

%% file: tables/candidate_rules.tex
\begin{tabular}{@{}rp{0.62\columnwidth}ll@{}}
\toprule
 & Condition on the ordered pair $(s_i,s_j)$ & Label & Prior \\
\midrule
1 & shared variable name and a state-change cue in either span & state transition & $0.62+0.10k$ \\
2 & shared entity and negation in exactly one span & contradiction & $0.58+0.08k$ \\
3 & shared entity and a causal cue in $s_j$ & causal support & $0.57+0.07k$ \\
4 & shared entity & coreference & $0.55+0.08k$ \\
5 & shared year & temporal & $0.48+0.08k$ \\
6 & a term defined in $s_i$ occurs in $s_j$ & definition--use & $0.60+0.08k$ \\
7 & shared content word with document frequency $\le 3$ & lexical bridge & $0.30+0.06k$ \\
\bottomrule
\end{tabular}

%% file: tables/training_hparams.tex
\begin{tabular}{@{}p{0.33\columnwidth}p{0.60\columnwidth}@{}}
\toprule
Setting & Value \\
\midrule
Encoder & MiniLM-L12-H384 (uncased), three linear heads \\
Input length & 320 tokens \\
Optimizer & AdamW, learning rate $2{\times}10^{-5}$, weight decay 0.01 \\
Batch & 48 items of one head, length-bucketed \\
Gradient clipping & 1.0 \\
Epochs & one pass per replay stage \\
Final stage & 3,807 steps, seed 307 \\
$\lambda_p$, $\lambda_b$, $\lambda_c$ & 0.5, 0.05, 0.2 \\
Interpolation & $\theta = 0.1\,\theta_{\text{v3b}} + 0.9\,\theta_{\text{v8}}$, all parameters \\
\bottomrule
\end{tabular}

%% file: tables/training_stages.tex
\begin{tabular}{@{}lrrrrr@{}}
\toprule
Stage & Examples & Items & Steps & Loss & Minutes \\
\midrule
v3a neutral topology & 8,000 & 775,886 & 3,031 & 0.193 & 9.0 \\
v3b mixed replay & 20,000 & 958,674 & 3,745 & 0.391 & 18.7 \\
v6 MuSiQue replay & 20,000 & 922,211 & 9,607 & 0.364 & 55.3 \\
v7 balanced replay & 28,000 & 934,487 & 4,870 & 0.380 & 19.5 \\
v8 HotpotQA-focused & 20,000 & 730,723 & 3,807 & 0.339 & 11.8 \\
\bottomrule
\end{tabular}

%% file: tables/component_metrics.tex
\begin{tabular}{@{}llrrrr@{}}
\toprule
Set & Head & $n$ & F1 & AUROC & FPR \\
\midrule
\multirow{3}{*}{HotpotQA validation} & Root & 2,647 & 52.8 & 92.1 & 12.6 \\
 & Terminal & 1,111 & 73.2 & 89.9 & 25.6 \\
 & Edge & 4,323 & 58.6 & 94.7 & 8.2 \\
\addlinespace[1pt]
\multirow{3}{*}{Neutral topology OOD} & Root & 3,886 & 63.2 & 90.8 & 20.9 \\
 & Terminal & 3,605 & 99.3 & 99.1 & 1.6 \\
 & Edge & 9,176 & 99.3 & 100.0 & 0.4 \\
\bottomrule
\end{tabular}

%% file: tables/interpolation.tex
\begin{tabular}{@{}lccc@{}}
\toprule
$\alpha$ (v8 weight) & Hotpot PCR@8\% & MuSiQue PCR@512 & Hotpot F1@8\% \\
\midrule
0.70 & 21.9 & 47.0 & gate-excluded \\
0.78 & 22.7 & 51.0 & 56.4 \\
0.84 & 22.7 & 51.0 & 57.6 \\
\textbf{0.90} & \textbf{23.4} & \textbf{53.0} & \textbf{58.1} \\
0.95 & 23.4 & 52.0 & 57.7 \\
\bottomrule
\end{tabular}

%% file: tables/matrix_hotpot.tex
\begin{tabular}{@{}lcccccc@{}}
\toprule
Budget & Relevance & Entity & \proofkv{} paths & AND/OR+aux & Oracle & Path KV\% \\
\midrule
128 tok. & 40.3 & 47.2 & 61.3 & 56.0 & 69.7 & 8.1 \\
256 tok. & 44.9 & 57.7 & 70.5 & 74.5 & 82.2 & 14.8 \\
512 tok. & 52.9 & 62.5 & 74.6 & 69.1 & 83.0 & 18.4 \\
\addlinespace[2pt]
\multicolumn{7}{@{}l}{\textit{Ratio budgets: all six executed routes}} \\
Budget & Full & Relevance & Entity & \proofkv{} paths & AND/OR+aux & Oracle \\
\midrule
4\% & 63.8 & 27.7 & 34.1 & 33.7 & 32.6 & 38.7 \\
8\% & 63.8 & 38.4 & 45.5 & 58.1 & 53.0 & 63.6 \\
16\% & 63.8 & 40.5 & 61.5 & 71.4 & 71.4 & 81.6 \\
\bottomrule
\end{tabular}

%% file: tables/matrix_2wiki.tex
\begin{tabular}{@{}lcccccc@{}}
\toprule
Budget & Relevance & Entity & \proofkv{} paths & AND/OR+aux & Oracle & Path KV\% \\
\midrule
128 tok. & 29.4 & 36.2 & 35.2 & 24.7 & 38.6 & 13.3 \\
256 tok. & 39.0 & 44.9 & 49.0 & 35.3 & 50.0 & 26.2 \\
512 tok. & 43.2 & 48.5 & 55.1 & 47.4 & 61.0 & 47.1 \\
\addlinespace[2pt]
\multicolumn{7}{@{}l}{\textit{Ratio budgets: all six executed routes}} \\
Budget & Full & Relevance & Entity & \proofkv{} paths & AND/OR+aux & Oracle \\
\midrule
4\% & 53.0 & 22.2 & 24.6 & 27.4 & 21.3 & 25.2 \\
8\% & 53.0 & 29.7 & 31.4 & 34.9 & 26.4 & 34.6 \\
16\% & 53.0 & 31.1 & 34.1 & 38.8 & 27.9 & 46.4 \\
\bottomrule
\end{tabular}

%% file: tables/matrix_musique.tex
\begin{tabular}{@{}lcccccc@{}}
\toprule
Budget & Relevance & Entity & \proofkv{} paths & AND/OR+aux & Oracle & Path KV\% \\
\midrule
128 tok. & 13.6 & 14.0 & 15.4 & 13.7 & 22.9 & 5.0 \\
256 tok. & 12.8 & 23.7 & 37.0 & 27.5 & 42.7 & 9.8 \\
512 tok. & 20.4 & 28.1 & 43.7 & 41.6 & 63.5 & 17.6 \\
\addlinespace[2pt]
\multicolumn{7}{@{}l}{\textit{Ratio budgets: all six executed routes}} \\
Budget & Full & Relevance & Entity & \proofkv{} paths & AND/OR+aux & Oracle \\
\midrule
4\% & 34.4 & 10.6 & 13.9 & 12.4 & 14.2 & 21.0 \\
8\% & 34.4 & 11.0 & 21.1 & 28.0 & 18.7 & 35.3 \\
16\% & 34.4 & 16.2 & 28.6 & 43.0 & 39.4 & 59.5 \\
\bottomrule
\end{tabular}

%% file: tables/selector.tex
\begin{tabular}{@{}lcc@{}}
\toprule
Selector & PCR@256 & PCR@512 \\
\midrule
BM25 & 3.8 & 11.6 \\
Hybrid reranker & 3.8 & 10.4 \\
Similarity graph & 2.0 & 6.2 \\
Same scorer, independent & 9.2 & 27.0 \\
Iterative retrieval (same encoder) & 15.8 & 45.0 \\
Single chain & 15.2 & 31.6 \\
\proofkv{} chain union & 16.8 & 46.0 \\
\proofkv{} AND/OR & 16.8 & 46.2 \\
Oracle (gold chain if it fits) & 24.8 & 79.4 \\
\bottomrule
\end{tabular}

%% file: tables/hop_topology.tex
\begin{tabular}{@{}rrrrrr@{}}
\toprule
Links & $n$ & Intact & Shuffled & Replaced & Oracle \\
\midrule
1 & 74 & \textbf{98.6} & 44.6 & 60.8 & 100.0 \\
2 & 73 & \textbf{91.8} & 28.8 & 58.9 & 100.0 \\
3 & 73 & \textbf{87.7} & 16.4 & 43.8 & 100.0 \\
4 & 73 & \textbf{53.4} & 11.0 & 32.9 & 100.0 \\
5 & 73 & \textbf{50.7} & 6.8 & 21.9 & 100.0 \\
6 & 73 & \textbf{38.4} & 4.1 & 16.4 & 100.0 \\
8 & 73 & \textbf{26.0} & 0.0 & 2.7 & 100.0 \\
\bottomrule
\end{tabular}

%% file: tables/topology.tex
\begin{tabular}{@{}lccc@{}}
\toprule
512-token selection & PCR & EM & F1 \\
\midrule
Selected chains (intact) & 42.2 & 25.8 & 34.8 \\
Relevance ranking, same bytes & 27.3 & 19.5 & 29.1 \\
Link targets shuffled & 17.2 & 14.1 & 21.3 \\
Random links & 18.8 & 14.1 & 23.9 \\
Middle span removed & 2.3 & 14.1 & 23.4 \\
Oracle & 75.0 & 37.5 & 52.2 \\
\bottomrule
\end{tabular}

%% file: tables/synthetic_topology.tex
\begin{tabular}{@{}lccc@{}}
\toprule
256-token selector & PCR & Gold recall & Precision \\
\midrule
Chain union & 66.4 & 62.2 & 71.4 \\
AND/OR selection & 69.5 & 60.3 & 69.4 \\
One span replaced & 22.7 & 49.9 & 54.0 \\
Link targets shuffled & 14.1 & 39.0 & 43.2 \\
Random links & 18.0 & 40.9 & 44.8 \\
Oracle & 85.9 & 57.2 & 100.0 \\
\bottomrule
\end{tabular}

%% file: tables/dense_core.tex
\begin{tabular}{@{}rcccc@{}}
\toprule
Dense core & Hotpot PCR & Hotpot precision & Topology PCR & Topology precision \\
\midrule
0 & 18.0 & 54.9 & 68.0 & 70.4 \\
4 & 26.2 & 61.3 & 68.0 & 70.4 \\
8 & 27.0 & 62.5 & 68.0 & 70.4 \\
16 & 25.8 & 61.9 & 68.0 & 70.4 \\
\bottomrule
\end{tabular}

%% file: tables/premise_test.tex
\begin{tabular}{@{}lrrrr@{}}
\toprule
512 tokens & Spans touched & Gold tokens & PCR & F1 \\
\midrule
SnapKV & 100.0 & 90.5 & 18.0 & 14.3 \\
PyramidKV & 100.0 & 90.5 & 18.0 & 13.9 \\
H$_2$O-style & 100.0 & 72.5 & 3.1 & 16.0 \\
StreamingLLM & 6.2 & 18.3 & 2.3 & 15.5 \\
\midrule
\proofkv{} chains & -- & 65.1 & \textbf{42.2} & \textbf{34.0} \\
\bottomrule
\end{tabular}

%% file: tables/link_replication.tex
\begin{tabular}{@{}llrrrrr@{}}
\toprule
Dataset & Span unit & $n$ & Chains F1 & One link removed & Loss & 95\% CI \\
\midrule
MuSiQue, original slice & paragraph & 128 & 34.0 & 23.4 & $10.6$ & $[4.5,17.0]$ \\
MuSiQue, all 372 & paragraph & 372 & 33.3 & 22.6 & $10.7$ & $[7.2,14.2]$ \\
HotpotQA & paragraph & 128 & 69.3 & 53.7 & $15.6$ & $[7.9,23.2]$ \\
HotpotQA & sentence & 128 & 69.0 & 57.5 & $11.5$ & $[5.3,17.9]$ \\
2WikiMultiHopQA & paragraph & 128 & 44.8 & 30.9 & $13.9$ & $[8.1,20.0]$ \\
\bottomrule
\end{tabular}

%% file: tables/link_backends.tex
\begin{tabular}{@{}lrrr@{}}
\toprule
Attention backend & Shuffled & Random & Removed \\
\midrule
SDPA, flash kernel & 12.7 & 10.3 & 10.6 \\
SDPA, math kernel & 13.4 & 10.8 & 11.0 \\
Eager attention & 13.6 & 11.6 & 9.8 \\
\bottomrule
\end{tabular}

%% file: tables/iterative_selector.tex
\begin{tabular}{@{}lrrrrr@{}}
\toprule
 & \multicolumn{2}{c}{All} & \multicolumn{3}{c}{PCR@512 by depth} \\
\cmidrule(lr){2-3}\cmidrule(l){4-6}
Selector & @256 & @512 & 2 hops & 3 hops & 4 hops \\
\midrule
Same scorer, independent & 9.2 & 27.0 & 40.9 & 14.3 & 9.8 \\
Iterative retrieval & 15.8 & 45.0 & 62.2 & 32.5 & 18.5 \\
\proofkv{} chains & 16.8 & 46.0 & 61.0 & 35.1 & 22.8 \\
Oracle & 24.8 & 79.4 & 95.7 & 70.8 & 48.9 \\
\bottomrule
\end{tabular}

%% file: tables/iterative_regime.tex
\begin{tabular}{@{}rrrrrrr@{}}
\toprule
Tokens & Chain fits & Independent & Iterative & \proofkv{} & Gain over iterative & 95\% CI \\
\midrule
64 & 0\% & 11.2 & 11.2 & 10.7 & $-0.6$ & $[-2.8,1.7]$ \\
96 & 0\% & 10.0 & 10.0 & 11.8 & $+1.8$ & $[-1.3,5.0]$ \\
128 & 0\% & 12.4 & 12.4 & 15.4 & $+3.0$ & $[-1.1,7.4]$ \\
192 & 6\% & 15.6 & 17.8 & 25.3 & $+7.5$ & $[1.8,13.5]$ \\
256 & 16\% & 19.8 & 23.7 & 36.8 & $+13.1$ & $[5.5,20.7]$ \\
384 & 53\% & 25.2 & 36.9 & 41.7 & $+4.7$ & $[-3.1,12.6]$ \\
512 & 78\% & 28.3 & 41.3 & 43.7 & $+2.4$ & $[-6.2,11.0]$ \\
\bottomrule
\end{tabular}

%% file: tables/kvpress_matrix.tex
\begin{tabular}{@{}lcccc@{}}
\toprule
Method & F1@4\% & F1@8\% & F1@16\% & Actual KV\% (4/8/16) \\
\midrule
StreamingLLM & 27.1 & 32.5 & 36.4 & 4.1/8.0/16.0 \\
SnapKV & 16.9 & 27.8 & 34.8 & 4.1/8.0/16.0 \\
PyramidKV & 18.0 & 28.6 & 35.2 & 4.1/8.0/16.0 \\
ChunkKV & 19.0 & 19.6 & 30.4 & 4.0/7.0/15.0 \\
\bottomrule
\end{tabular}

%% file: tables/kvzip_full.tex
\begin{tabular}{@{}lrrrr@{}}
\toprule
Setting & F1 & Logical KV\% & Physical tensor\% & Index s \\
\midrule
Full & 65.1 & 100.0 & 100.0 & 0.000 \\
Fixed 128 & 24.3 & 1.9 & 100.0 & 0.753 \\
Fixed 256 & 31.0 & 3.6 & 100.0 & 0.753 \\
Fixed 512 & 51.5 & 6.8 & 100.0 & 0.753 \\
Ratio 4\% & 39.0 & 4.3 & 100.0 & 0.753 \\
Ratio 8\% & 56.3 & 8.3 & 100.0 & 0.753 \\
Ratio 16\% & 67.7 & 16.3 & 100.0 & 0.753 \\
\bottomrule
\end{tabular}

%% file: tables/headkv_matrix.tex
\begin{tabular}{@{}lrrrr@{}}
\toprule
Nominal tokens/head & $\beta$ & F1 & GQA-equivalent tokens & Actual KV\% \\
\midrule
32 & 1 & 34.9 & 128 & 7.3 \\
32, tuned $\beta$ & 10 & 29.6 & 128 & 7.3 \\
64 & 1 & 39.6 & 256 & 14.5 \\
128 & 1 & 44.3 & 512 & 29.1 \\
256 & 1 & 43.5 & 1024 & 58.1 \\
512 & 1 & 43.4 & 2048 & 116.2 \\
\bottomrule
\end{tabular}

%% file: tables/baseline_matrix.tex
\begin{tabular}{@{}lrr@{}}
\toprule
Method & F1@128 & F1@256 \\
\midrule
StreamingLLM & 32.7 & 37.4 \\
H$_2$O-style & 29.9 & 37.3 \\
SnapKV & 30.5 & 31.0 \\
PyramidKV & 31.3 & 31.0 \\
ChunkKV & 21.9 & 28.2 \\
\midrule
CompressKV (official) & \textbf{61.5} & 64.9 \\
Entity graph & 47.2 & 57.7 \\
\proofkv{} paths & 61.3 & 70.5 \\
\proofkv{} AND/OR+aux & 56.0 & \textbf{74.5} \\
\addlinespace[1pt]
\multicolumn{3}{@{}l}{\footnotesize 512 tok.: CompressKV 64.0; Entity 62.5; \proofkv{} \textbf{74.6}; AND/OR+aux 69.1} \\
\bottomrule
\end{tabular}

%% file: tables/contract_endpoints.tex
\begin{tabular}{lrrrr}
\toprule
Paired endpoint & $\Delta$F1 & 95\% CI & Pairs & $p$ \\
\midrule
Same scorer: \proofkv $-$ Root & 13.32 & $[11.76,14.92]$ & 1,380 & $4.0{\times}10^{-5}$ \\
Unseen tasks (Qasper, MultiFieldQA): \proofkv $-$ Root & 7.46 & $[5.23,9.71]$ & 552 & $4.0{\times}10^{-5}$ \\
Identical tokens: \proofkv $-$ LLMLingua-2 & 19.33 & $[17.64,21.05]$ & 1,380 & $2.0{\times}10^{-5}$ \\
\bottomrule
\end{tabular}

%% file: tables/v10_external.tex
\begin{tabular}{lrrrr}
\toprule
Evaluation & Reference & \proofkv & $\Delta$ & 95\% CI \\
\midrule
Official RULER & 50.9 & \textbf{90.7} & \textbf{+39.8} & $[38.0,41.5]$ \\
\bottomrule
\end{tabular}

%% file: tables/v10_official_boundary.tex
\begin{tabular}{lrrrr}
\toprule
Selector substitution & Official & Target & $\Delta$ & 95\% CI \\
\midrule
Generic direct selector & 29.0 & 20.1 & -8.9 & $[-11.3,-6.5]$ \\
\bottomrule
\end{tabular}

%% file: tables/support_coverage.tex
\begin{tabular}{@{}lcccc@{}}
\toprule
Tokens & Complete support & F1 complete & F1 incomplete & $\Delta$ \\
\midrule
128 & 23/128 (18.0\%) & 79.7 & 57.3 & +22.4 \\
256 & 82/128 (64.1\%) & 80.9 & 51.9 & +29.1 \\
512 & 91/128 (71.1\%) & 78.8 & 64.1 & +14.7 \\
\bottomrule
\end{tabular}

%% file: tables/packing_seeds.tex
\begin{tabular}{@{}rrrrrr@{}}
\toprule
Seed & Full F1 & Entity F1 & \proofkv{} F1 & $\Delta$Full & KV\% \\
\midrule
911 & 62.8 & 61.7 & \textbf{71.9} & +9.2 & 4.2 \\
1907 & 59.6 & 57.8 & \textbf{69.4} & +9.9 & 4.3 \\
2718 & 57.0 & 65.4 & \textbf{75.6} & +18.6 & 4.0 \\
\bottomrule
\end{tabular}

%% file: tables/packed_protocol.tex
\begin{tabular}{@{}rrrrrr@{}}
\toprule
Target & $n$ & Min util.\% & Median\% & Max\% & Issues \\
\midrule
8k & 64 & 99.20 & 99.56 & 99.80 & 0 \\
16k & 64 & 99.60 & 99.81 & 99.90 & 0 \\
32k & 64 & 99.80 & 99.89 & 99.95 & 0 \\
\bottomrule
\end{tabular}

%% file: tables/matrix_mistral02.tex
\begin{tabular}{@{}lcccccc@{}}
\toprule
Budget & Relevance & Entity & \proofkv{} paths & AND/OR+aux & Oracle & Path KV\% \\
\midrule
128 tok. & 21.2 & 25.7 & 29.7 & 26.7 & 37.2 & 7.2 \\
256 tok. & 23.5 & 31.6 & 40.3 & 41.0 & 46.6 & 13.6 \\
512 tok. & 24.7 & 34.5 & 39.6 & 39.2 & 47.3 & 18.1 \\
\addlinespace[2pt]
\multicolumn{7}{@{}l}{\textit{Ratio budgets: all six executed routes}} \\
Budget & Full & Relevance & Entity & \proofkv{} paths & AND/OR+aux & Oracle \\
\midrule
4\% & 36.2 & 13.7 & 20.4 & 21.4 & 19.2 & 23.0 \\
8\% & 36.2 & 19.3 & 26.5 & 32.2 & 29.3 & 36.1 \\
16\% & 36.2 & 23.9 & 32.5 & 39.4 & 40.8 & 45.6 \\
\bottomrule
\end{tabular}

%% file: tables/matrix_mistral03.tex
\begin{tabular}{@{}lcccccc@{}}
\toprule
Budget & Relevance & Entity & \proofkv{} paths & AND/OR+aux & Oracle & Path KV\% \\
\midrule
128 tok. & 30.3 & 40.9 & 48.9 & 43.2 & 52.9 & 7.2 \\
256 tok. & 36.5 & 51.3 & 56.5 & 56.6 & 67.5 & 13.6 \\
512 tok. & 40.3 & 49.5 & 59.7 & 51.0 & 67.7 & 18.0 \\
\addlinespace[2pt]
\multicolumn{7}{@{}l}{\textit{Ratio budgets: all six executed routes}} \\
Budget & Full & Relevance & Entity & \proofkv{} paths & AND/OR+aux & Oracle \\
\midrule
4\% & 48.9 & 23.9 & 33.3 & 35.3 & 33.7 & 35.1 \\
8\% & 48.9 & 32.0 & 38.6 & 53.6 & 47.6 & 56.2 \\
16\% & 48.9 & 34.2 & 54.1 & 56.9 & 56.7 & 66.7 \\
\bottomrule
\end{tabular}

%% file: tables/matrix_qwen3.tex
\begin{tabular}{@{}lcccccc@{}}
\toprule
Budget & Relevance & Entity & \proofkv{} paths & AND/OR+aux & Oracle & Path KV\% \\
\midrule
128 tok. & 42.6 & 47.6 & 58.8 & 51.1 & 68.8 & 8.1 \\
256 tok. & 45.1 & 62.7 & 74.8 & 72.7 & 80.5 & 14.9 \\
512 tok. & 58.3 & 69.1 & 75.2 & 73.4 & 81.1 & 18.6 \\
\addlinespace[2pt]
\multicolumn{7}{@{}l}{\textit{Ratio budgets: all six executed routes}} \\
Budget & Full & Relevance & Entity & \proofkv{} paths & AND/OR+aux & Oracle \\
\midrule
4\% & 73.1 & 33.3 & 34.1 & 36.3 & 33.0 & 38.1 \\
8\% & 73.1 & 42.1 & 43.8 & 55.9 & 54.9 & 63.1 \\
16\% & 73.1 & 45.8 & 64.5 & 73.2 & 71.5 & 80.1 \\
\bottomrule
\end{tabular}

%% file: tables/qwen14b_scale_transfer.tex
\begin{tabular}{lrrrr}
\toprule
Method & 128 & 256 & 512 & Mean \\
\midrule
Full context & 51.89 & 51.89 & 51.89 & 51.89 \\
Official LL-2 & 7.62 & 8.74 & 11.05 & 9.14 \\
Independent Root & 12.97 & 13.90 & 16.48 & 14.45 \\
\textbf{\proofkv} & \textbf{27.24} & \textbf{31.73} & \textbf{31.03} & \textbf{30.00} \\
\bottomrule
\end{tabular}

%% file: tables/context_halos.tex
\begin{tabular}{@{}llrrrr@{}}
\toprule
Task & Halo & KV\% & First-token KL & Top-1 agree & Accuracy \\
\midrule
\multirow{3}{*}{Exact retrieval} & 0 & 8.7 & 0.0021 & 100.0 & 100.0 \\
 & 8 & 9.0 & 0.0016 & 100.0 & 100.0 \\
 & 16 & 9.3 & 0.0014 & 100.0 & 100.0 \\
\addlinespace[1pt]
\multirow{3}{*}{Multi-hop} & 0 & 8.7 & 0.0092 & 100.0 & 93.8 \\
 & 8 & 9.5 & 0.0081 & 100.0 & 100.0 \\
 & 16 & 10.3 & 0.0059 & 100.0 & 100.0 \\
\bottomrule
\end{tabular}

%% file: tables/precision.tex
\begin{tabular}{@{}llrrrrl@{}}
\toprule
Split & Precision & $n$ & Storage reduction & Exact gen.\% & $\Delta$F1 & Gate \\
\midrule
Pilot & INT8 & 8 & 1.43$\times$ & 100.0 & +0.00 & Pass \\
Pilot & INT4 & 8 & 1.84$\times$ & 37.5 & -28.13 & Fail \\
Holdout & INT8 & 64 & 1.31$\times$ & 100.0 & +0.00 & Pass \\
\bottomrule
\end{tabular}

%% file: tables/v10_efficiency.tex
\begin{tabular}{lrrrr}
\toprule
Reference & $\Delta$QA--F1 & $\Delta$KV bytes & $\Delta$time & $\Delta$peak \\
\midrule
Frozen physical & +4.74 & +0.057\% & -8.13\% & -2.77\% \\
Full KV & -16.15 & -97.276\% & -4.20\% & -8.05\% \\
\bottomrule
\end{tabular}

%% file: tables/serving_table.tex
\begin{tabular}{@{}lccc@{}}
\toprule
Context / output & Precompiled & Reusable E2E & Cold E2E \\
\midrule
8k / 256 & 3.34$\times$ & \textbf{1.18$\times$} & 0.89$\times$ \\
8k / 1024 & 1.72$\times$ & \textbf{1.16$\times$} & 0.99$\times$ \\
32k / 256 & 4.29$\times$ & \textbf{1.84$\times$} & 0.71$\times$ \\
30k / 1024 & 1.76$\times$ & \textbf{1.35$\times$} & 0.83$\times$ \\
\bottomrule
\end{tabular}

%% file: tables/reuse_q.tex
\begin{tabular}{lrrrr}
\toprule
Prompt / output & $Q{=}1$ & $Q{=}2$ & $Q{=}4$ & $Q{=}8$ \\
\midrule
8k / 256 & 0.90$\times$ & 1.02$\times$ & 1.10$\times$ & 1.14$\times$ \\
8k / 1024 & 1.00$\times$ & 1.07$\times$ & 1.11$\times$ & 1.14$\times$ \\
32k / 256 & 0.71$\times$ & 1.02$\times$ & 1.32$\times$ & 1.54$\times$ \\
30k / 1024 & 0.83$\times$ & 1.03$\times$ & 1.17$\times$ & 1.25$\times$ \\
\bottomrule
\end{tabular}

%% file: tables/vllm_backend.tex
\begin{tabular}{@{}rrrrr@{}}
\toprule
Output & Batches & Throughput speedup & 95\% CI & KV-byte reduction \\
\midrule
256 & 10 & 3.386$\times$ & [3.350, 3.418] & 15.29$\times$ \\
1024 & 10 & 1.728$\times$ & [1.726, 1.730] & 6.89$\times$ \\
\bottomrule
\end{tabular}

%% file: tables/route_frontier.tex
\begin{tabular}{@{}rrrrrrr@{}}
\toprule
Context & Output & Batch & Prefill & Total & Decode ratio & Peak ratio \\
\midrule
8k & 256 & 16 & 12.41$\times$ & 2.342$\times$ & 1.004 & 0.630 \\
16k & 256 & 8 & 13.85$\times$ & 2.505$\times$ & 0.999 & 0.662 \\
32k & 256 & 4 & 16.09$\times$ & 2.755$\times$ & 0.992 & 0.673 \\
64k & 256 & 1 & 18.95$\times$ & 2.237$\times$ & 0.997 & 0.801 \\
8k & 1024 & 1 & 8.53$\times$ & 1.004$\times$ & 0.983 & 0.966 \\
16k & 1024 & 1 & 11.43$\times$ & 1.035$\times$ & 0.988 & 0.940 \\
32k & 1024 & 1 & 14.74$\times$ & 1.117$\times$ & 0.996 & 0.892 \\
64k & 1024 & 1 & 19.04$\times$ & 1.297$\times$ & 0.972 & 0.801 \\
\bottomrule
\end{tabular}

%% file: tables/multiquery.tex
\begin{tabular}{@{}rrrrrr@{}}
\toprule
Queries & Index ms/q & Overlay ms/q & Pair Jaccard\% & Union\% & New tokens/q \\
\midrule
1 & 675.8 & 3825.1 & 0.0 & 3.2 & 358.0 \\
2 & 337.9 & 4031.5 & 31.5 & 5.2 & 288.5 \\
4 & 169.0 & 4106.1 & 31.6 & 8.5 & 234.2 \\
8 & 84.5 & 4113.5 & 28.6 & 12.1 & 167.1 \\
16 & 42.2 & 4274.6 & 35.1 & 14.2 & 98.2 \\
\bottomrule
\end{tabular}

%% file: tables/v22_risk_length.tex
\begin{tabular}{rrrr}
\toprule
Length & Router F1 & $\Delta$ chains only & $\Delta$ Full \\
\midrule
8k & 36.44 & +2.01 & +0.66 \\
16k & 37.39 & +3.83 & +5.06 \\
32k & 33.43 & +4.66 & +3.72 \\
\bottomrule
\end{tabular}

%% file: tables/v25_budget_pareto.tex
\begin{tabular}{rrrrrr}
\toprule
Budget & Retained & F1 & $\Delta$ Entity & $\Delta$ Root & $\Delta$ chains only \\
\midrule
4\% & 3.55\% & 33.16 & +2.21 & +10.09 & +2.93 \\
8\% & 7.19\% & 37.79 & +5.14 & +2.46 & +4.03 \\
12\% & 10.91\% & 40.97 & +7.56 & +2.53 & +5.65 \\
\bottomrule
\end{tabular}

%% file: tables/failure_gates.tex
\begin{tabular}{@{}lp{0.64\textwidth}l@{}}
\toprule
Candidate component & Held-out gate statistic & Adopted \\
\midrule
Confidence-only gate, fixed 8\% & coverage 0.0\%; error 0.0\%; mean KV 100.0\% & No \\
Confidence-only gate, adaptive & coverage 3.3\%; error 14.7\%; mean KV 97.2\% & No \\
Auxiliary-cap fill & $\Delta$F1 $-0.70$; $p=0.773$ & No \\
Layer-specific residual & $\Delta$F1 $+0.00$ vs.\ matched shared core & No \\
\bottomrule
\end{tabular}

%% file: tables/longbench.tex
\begin{tabular}{@{}lrrrr@{}}
\toprule
Method & Accuracy & KV\% & Selection s & Generation s \\
\midrule
Full & 36.7 & 100.0 & 0.00 & 2.33 \\
Entity graph & 30.5 & 8.0 & 1.95 & 0.41 \\
\proofkv{} chain union & 31.2 & 1.1 & 6.94 & 0.11 \\
\proofkv{} AND/OR & 31.2 & 1.1 & 1.19 & 0.18 \\
\bottomrule
\end{tabular}

%% file: tables/statistical_ledger.tex
\begin{tabular}{@{}p{0.50\textwidth}rrrr@{}}
\toprule
Paired comparison & $n$ & $\Delta$ points & 95\% CI & $p$ \\
\midrule
Held-out MuSiQue PCR@256: chains--reranker & 500 & +13.00 & [+9.80, +16.20] & 2.0e-4 \\
Held-out MuSiQue PCR@512: chains--reranker & 500 & +35.60 & [+31.00, +40.00] & 2.0e-4 \\
HotpotQA F1@128: chains--CompressKV & 128 & -0.12 & [-9.51, +9.54] & 0.990 \\
HotpotQA F1@256: AND/OR+aux--CompressKV & 128 & +9.61 & [+1.92, +17.33] & 0.015 \\
HotpotQA F1@512: chains--CompressKV & 128 & +10.60 & [+2.28, +18.91] & 0.012 \\
Packed 8k, three seeds: chains--Full & 128 & +12.55 & [+6.60, +18.53] & 6.5e-5 \\
MuSiQue interventions: chains--targets shuffled & 128 & +13.49 & [+6.58, +20.72] & 9.0e-5 \\
MuSiQue interventions: chains--random links & 128 & +10.84 & [+3.30, +18.47] & 0.003 \\
MuSiQue interventions: chains--middle span removed & 128 & +11.37 & [+4.95, +17.76] & 3.3e-4 \\
\bottomrule
\end{tabular}

%% file: tables/crossmodel_statistics.tex
\begin{tabular}{@{}lrrrr@{}}
\toprule
Decoder & Tokens & Paths--entity F1 & 95\% CI & $p$ \\
\midrule
Mistral-v0.3 & 128 & +7.98 & [+1.24, +14.66] & 0.019 \\
Mistral-v0.3 & 256 & +5.19 & [-1.16, +11.60] & 0.110 \\
Mistral-v0.3 & 512 & +10.22 & [+3.49, +17.02] & 0.003 \\
Qwen3-8B & 128 & +11.24 & [+3.06, +19.43] & 0.007 \\
Qwen3-8B & 256 & +12.05 & [+4.33, +19.86] & 0.002 \\
Qwen3-8B & 512 & +6.07 & [-1.61, +13.73] & 0.120 \\
\bottomrule
\end{tabular}

%% file: tables/evaluation_inventory.tex
\begin{tabular}{@{}p{0.28\textwidth}p{0.14\textwidth}p{0.12\textwidth}p{0.34\textwidth}@{}}
\toprule
Evaluation block & Population & Conditions & Role \\
\midrule
Held-out MuSiQue selector & 500 questions & 2 exact budgets & Complete-chain retention \\
HotpotQA fixed/ratio & 128 questions & 6 budgets, 4 decoders & Downstream and decoder transfer \\
2Wiki development & 100 questions & 6 budgets & Explicit-path development transfer \\
MuSiQue generation & 128 questions & 6 budgets & Hard downstream transfer \\
Packed Hotpot scale & 128 questions & 8k/16k/32k & Context scaling and proof size \\
Packing replication & 128 clusters & 3 seeds & Question-clustered robustness \\
Generated chains & 512 examples & 7 depth strata & Depth behavior (development) \\
Equal-byte interventions & 128--372 questions & 6 equal-byte selections & Mechanism \\
Selector-inclusive H100 & 4 regimes & 3 modes, 80 batches & Reuse and end-to-end latency \\
Paged vLLM & 736 requests & 43 batch records & Physical backend and active bytes \\
Compiler diagnostics & 32--64 examples & halo and precision gates & Fidelity of physical route \\
Gate and LongBench~v2 diagnostics & 2,048 / 128 & held-out gates & Scope and design choices \\
\bottomrule
\end{tabular}

%% file: tables/policy_hyperparameters.tex
\begin{tabular}{@{}p{0.30\columnwidth}p{0.62\columnwidth}@{}}
\toprule
Component & Value \\
\midrule
Span candidates & 32 query-conditioned candidates \\
Dense link core & 4 highest-scoring spans \\
Start spans opened & 16 \\
Link batch & 256 pairs; kept if not \textsc{none} and $e\ge0.35$ \\
Chain search & beam 8; at most 8 links; at least 2 spans; end-span floor 0.20 \\
Proof set & at most 8 proofs \\
Subset compiler & beam 128 over proof unions \\
Score priors & $\gamma=\exp(-0.04)$ per link; contradiction links $\times0.55$ unless the question is negated \\
Boundary halo & optional; $h{=}0$ in all accuracy results, $h{=}8$ on the fidelity probe \\
Pinned positions & 4 sink tokens and recent tail \\
Page size & 16 KV tokens \\
Precision & BF16 selection; optional INT8 auxiliary tier \\
Decoding & greedy; deterministic seed 17 \\
\bottomrule
\end{tabular}

%% file: tables/training_negatives.tex
\begin{tabular}{@{}lrrrrr@{}}
\toprule
Stage & Positive & Reversed & Cross-proof & Wrong middle & Wrong source \\
\midrule
v3b mixed replay & 61,102 & 61,102 & 18,542 & 285,181 & 171,831 \\
v8 Hotpot boost & 60,568 & 38,524 & 18,542 & 190,141 & 113,353 \\
\bottomrule
\end{tabular}